%% file: main.tex
\PassOptionsToPackage{table}{xcolor}
\documentclass{article}
\input{preamble}

\title{\raggedright\ourmethodnospace: Segment Any \lego Model through Chain of Disassembly}

\input{authors}

\iclrfinalcopy

\begin{document}
\maketitle
\vspace{-16pt}

\input{sec0_abstract}
\begingroup
\setlength{\intextsep}{3pt plus 1pt minus 1pt}
\input{images/teaser}
\endgroup
\vspace{-5pt}
\begingroup
\setlength{\parskip}{5pt plus .5pt minus 1pt}
\input{sec1_introduction}
\input{sec2_related_work}

\par\endgroup
\input{sec3_formulation}
\input{sec4_chain}
\input{sec5_data_and_train}
\input{sec6_experiment}
\input{sec7_conclusion}

\subsection*{AI use statement}

In this work, we used our proposed \ourmethod as an annotation engine to generate part pseudo-labels for the \lego models, which were used as training data for \ourmethodflashnospace.
We have not used generative AI tools for developing theoretical models or conceptual frameworks, designing or providing feedback on research methodology or experiments, implementing methods, cleaning or reformatting datasets, supporting qualitative or thematic data analysis, or interpreting results.
Formulating mathematical claims, providing critical ingredients for proving mathematical claims, assisting in the writing of proofs, proposing or refining hypotheses, and assisting with translation are not applicable to this work.
Additionally, we used generative AI tools for summarizing or analyzing existing literature, editing the research paper to improve readability, and drafting MLLM prompts.
We have reviewed all AI-assisted work.
All authors carefully read the original literature, and all AI-assisted edits were also carefully reviewed by the authors.
We take responsibility for the final content of this work, including text, claims or artifacts produced with the aid of generative AI.

\bibliography{bibliography}
\bibliographystyle{iclr2027_conference}

\end{document}

%% file: preamble.tex
\usepackage{iclr2027_conference,times}
\usepackage{graphicx}
\usepackage{booktabs}
\usepackage{multirow}
\usepackage{tabularx}
\usepackage{wrapfig}
\usepackage{needspace}
\usepackage{float}
\usepackage{amsmath}
\usepackage{microtype}
\usepackage[hidelinks]{hyperref}
\usepackage{xcolor}

\def\ie{\emph{i.e.}}
\def\eg{\emph{e.g.}}
\def\etc{{\em etc.}}
\def\lego{{LEGO\textsuperscript{\ulcshape\textregistered} }}
\def\legonospace{{LEGO\textsuperscript{\ulcshape\textregistered}}}
\def\ourmethod{LEGO SAM }
\def\ourmethodnospace{LEGO SAM}
\def\ourmethodflash{LEGO SAM Flash }
\def\ourmethodflashnospace{LEGO SAM Flash}

\definecolor{bestred}{RGB}{20, 65, 120}
\definecolor{secondred}{RGB}{65, 120, 175}
\newcommand{\best}[1]{\textbf{{\textcolor{bestred}{#1}}}}
\newcommand{\second}[1]{\textbf{\textcolor{secondred}{#1}}}

%% file: authors.tex
\author{
Jiahao Ge$^{1}$\thanks{These authors contributed equally to this work.}
\quad
Hanyou Zheng$^{1}$\footnotemark[1]
\quad
Runsong Zhu$^{1}$
\quad
Hao Xu$^{2}$
\quad
Chi-Wing Fu$^{1}$
\\[3pt]
$^{1}$The Chinese University of Hong Kong
\quad
$^{2}$Unicus\textsuperscript{\textregistered} Research
\\[1pt]
\small\textrm{\{jiahaoge, hyzheng, 1155183723\}@link.cuhk.edu.hk}\quad
\textrm{hao.xu@maic.fun}\quad
\textrm{cwfu@cse.cuhk.edu.hk}
}

%% file: sec0_abstract.tex
\begin{abstract}
This paper introduces \ourmethodnospace, the first 3D segmentation framework for partitioning \lego models into semantic parts.
To start, we formulate \lego segmentation at atom level
with our generalized LEGO-Atomizer
to bypass ambiguities in brick-level semantics.
We then design
a training-free Chain-of-Disassembly (CoD) method to segment the atomized \lego assemblies.
Our method jointly leverages visual evidence from a 2D MLLM and structural priors from foundational 3D segmentation models, and
takes out well-segmented parts iteratively based on multi-view consistency to reduce occlusion and simplify part relations.
Also, we take CoD as a data engine to generate \lego annotations
(1.86M
atoms and 67K semantic parts) and take them as supervision
to train \ourmethodflashnospace, a fast native end-to-end \lego segmentor, with residual adapters and an atom-level segmentation head.
Further,
we build \ourmethodnospace Bench, the first \lego segmentation benchmark
for quantitative evaluation,
providing 347K atoms and 6.4K parts for a wide variety of \lego models,~\eg, indoor rooms, animals, buildings, \textit{etc.}
Experiments show that \ourmethod achieves leading performance, outperforming the strongest baseline by 31.18\%, and also facilitates various assembly-aware downstream applications such as semantic-aware instruction generation, text-guided grounding, and object/part retrieval.
Our code and dataset will be publicly available.

\end{abstract}

%% file: images/teaser.tex
\begin{figure}[H]
    \centering
    \includegraphics[width=0.915\textwidth]{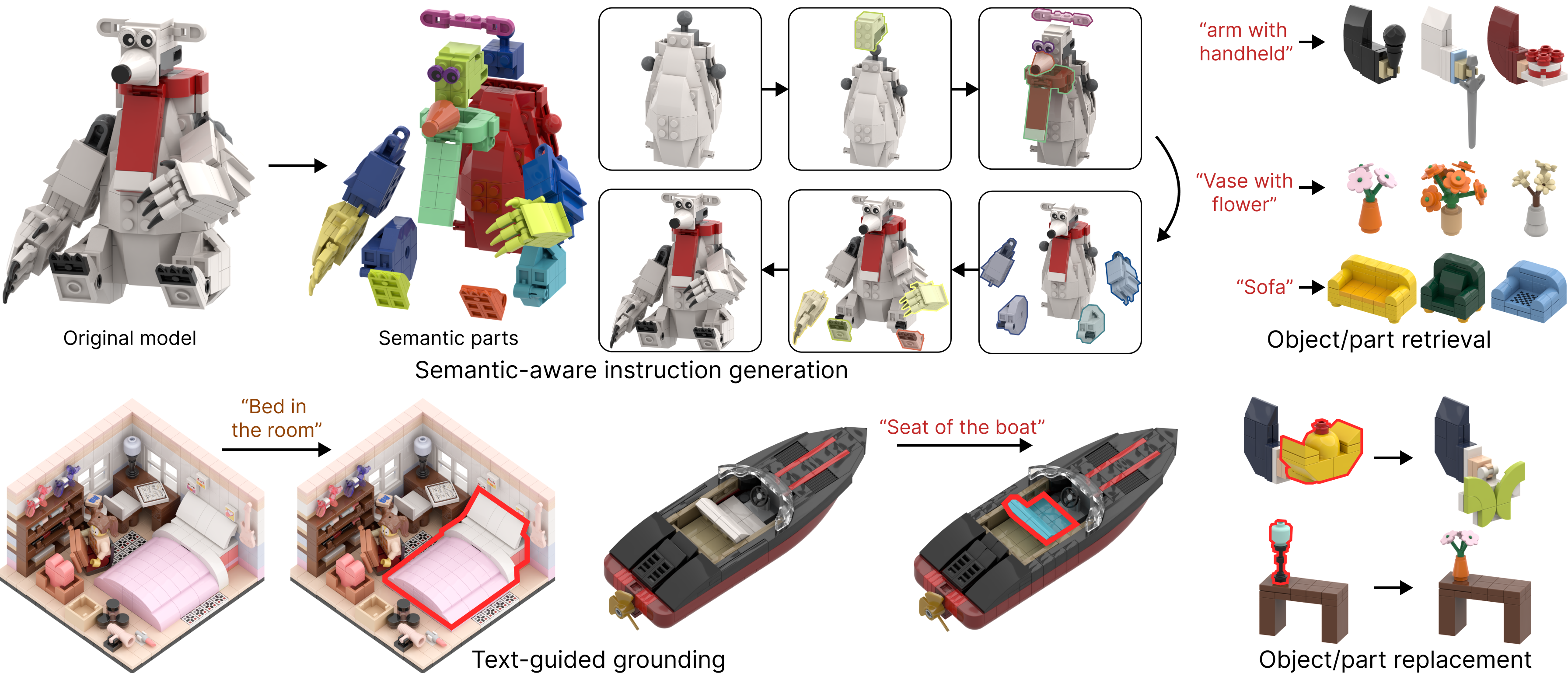}
    \vspace*{-2.5mm}
    \caption{
        Downstream applications enabled by the semantic information introduced by \ourmethodnospace.
    }
    \label{fig:teaser}
\end{figure}

%% file: sec1_introduction.tex
\section{Introduction}

The \lego system~\citep{lego_group_system} provides versatile building blocks for reproducing many different things in the world.
As \lego models are expressive and physically realizable, they have attracted immense research interest.
While early works center on automating \lego construction~\citep{gower-1998-Lego,testuz-2013-automatic,luo-2015-legolization}, learning-based methods are introduced recently for various \legonospace-related tasks,~\eg,
instruction grounding~\citep{wang2022translatinglego},
brick classification~\citep{vidal2023brickognize},
assembly sequence prediction~\citep{yan2025neuralassembler},
manual-guided robotic manipulation~\citep{Gu_2026_CVPR},
diffusion-based generation~\citep{ge-2024-micro-buildings},
and autoregressive generation~\citep{pun-2025-brickgpt,xu-2025-lego-ace, kulits2026bricknet}.

Despite the great progress, current methods mainly study
spatial relations and brick connectivity,
overlooking the {\em semantics in \lego assemblies\/}.
As \lego models are often created to reproduce the real world, local groups of bricks are usually associated with meaningful parts in a \lego model.
Moreover, compared with existing \lego design approaches, which are largely based on a brick-by-brick construction, approaches with semantic understanding of \lego models can open up many new
downstream applications.
As Figure~\ref{fig:teaser} shows,~\eg, we can automate the generation of instruction manuals with part semantics,~\ie, after building each semantic part, we can then compose the parts into the overall assembly.
We can retrieve objects/parts in existing \lego designs and ground natural-language descriptions to locate specific objects in a scene.
Also, we can edit \lego models at object/part level rather than tediously editing brick by brick.

\lego models are fundamentally different from conventional 3D shapes, posing challenges when transferring existing 3D segmentation methods to handle them.
Multi-view lifting methods~\citep{deng2026geosam2, tang2024samesh} infer labels mainly from visible surfaces and miss
occluded interior structures,
while feedforward 3D segmentors~\citep{ma2025p3sam, Liu_2025_ICCV} operate on points or mesh faces, thus fragmenting the brick boundaries.
Also, there are no dedicated data for \lego segmentation.
These limitations motivate us to derive a \legonospace-aware approach that jointly exploits semantic cues, 3D structural priors, and the assemblability of \lego models.

We therefore propose \ourmethodnospace, the first \lego segmentation framework.
First, we formulate \lego segmentation over atoms, the smallest non-decomposable \lego units,
achieving assembly-aware granularity while resolving brick-level semantic ambiguity without over fragmentation.
\ourmethod is built on our Chain of Disassembly (CoD), which integrates 2D semantic evidence from a multimodal large language model (MLLM) with structural priors from a pretrained 3D segmentor.
By iteratively removing well-segmented parts based on multi-view consistency, we can expose occluded structures and simplify the remaining part relations.
Further, we develop \ourmethodflashnospace, a fast native end-to-end \lego segmentor with lightweight residual adapters and an atom-level segmentation head.
To support training, we build the first \lego segmentation dataset over 4,000 \lego models using CoD as an annotation engine.
To support evaluation, we build \ourmethodnospace Bench, a manually annotated benchmark of 300 models that span diverse categories.
Experimental results show that both \ourmethod and \ourmethodflash substantially outperform existing 3D segmentation baselines and support downstream applications such as semantic-aware instruction generation, text-guided grounding, object/part retrieval, and part replacement.

Main contributions are summarized below.
(i)
    We propose to segment \lego assemblies at atom level with a generalized LEGO-Atomizer to handle diverse brick types, enabling fine-grained \lego segmentation.
(ii)
    We propose \ourmethod with CoD, the first framework for atom-level \lego segmentation, integrating semantic reasoning, 3D structural priors, and iterative
    disassembly.
(iii)
    We distill the semantic understanding of \ourmethod into \ourmethodflashnospace, an efficient end-to-end \lego segmentor with residual adapters and an atom-level segmentation head.
(iv)
    We construct the first \lego segmentation dataset and benchmark, \ourmethodnospace Bench, and demonstrate multiple semantics-aware downstream applications.
All the code and data will be made publicly available.

%% file: sec2_related_work.tex
\section{Related Work}

\paragraph*{Traditional 3D Part Segmentation.}
Traditionally, 3D part segmentation is cast as a classification task that operates at the primitive level of various 3D representations.
Methods for point clouds~\citep{qi2017pointnet,qi2017pointnetpp,wang2019dgcnn,zhao2021pointtransformer,wu2024ptv3,graham2018sscn} operate on points typically sampled or scanned from object surfaces.
Methods for 3D meshes~\citep{hanocka2019meshcnn,sharp2022diffusionnet,liang2022meshmae,zhou2023met}
exploit the mesh topologies to define learning operators on mesh elements,~\ie, edges, vertices, faces, and local patches, whereas
methods for CAD models~\citep{lambourne2021brepnet,jayaraman2021uvnet}
learn boundary representations through message passing among adjacent topological entities.

\vspace*{-2mm}
\paragraph*{Zero-shot 3D Part Segmentation.}

Early 3D segmentation methods are limited to objects of closed-set categories and require costly manual annotations.
One approach to address these limitations is to leverage
2D foundation models~\citep{radford2021clip, li2022glip, kirillov2023segmentanything, ravi2025sam2, carion2026sam3, oquab2023dinov2, liu2024groundingdino, team2025gemini},~\eg,
rendering 3D objects into multiple views and lifting 2D predictions to 3D.
Others aggregate SAM masks across views for class-agnostic segmentation~\citep{tang2024samesh, yang2023sam3d, xu2023sampro3d, yang2024sampart3d, ling2026feature, zhu2024pcf,zhu2025rethinking,deng2026geosam2}, or incorporate text prompts for open-vocabulary segmentation~\citep{liu2023partslip, abdelreheem2023satr, zhou2023partslippp, xue2023zerops, zhong2024meshsegmenter,zhu2026cos3d,umam2024partdistill}.
Recent feedforward methods learn part-aware 3D representations from native 3D segmentation data and pseudo-labels~\citep{Liu_2025_ICCV, ma2025p3sam, ma2025find3d, zhou2025pointsam, zhu2026eps3d, liu2026entity3r,zhu2026partsam, Hadgi_2026_CVPR, Su_2026_CVPR, Jin_2026_CVPR, zhou2026meshfm}.
Despite the great progress, \lego models are fundamentally very different from conventional 3D data.
They are 3D assemblies built by discrete interconnected bricks.
The segmentation should account not only for the exterior surfaces but also the interior bricks that are possibly occluded when viewed from the outside.
Hence, we innovate a
chain-of-disassembly
framework to jointly leverage 2D visual evidence from an MLLM and 3D structural prior from an open-world 3D segmentor.

\vspace*{-2mm}
\paragraph*{\lego Systems.}
Research on \lego has a long history.
Early works focus on
creating \lego sculptures using basic bricks~\citep{gower-1998-Lego,testuz-2013-automatic, petrovic-2001-solving, peysakhovRepresentationEvolutionLegobased, leeFindingOptimalLEGO2015, luo-2015-legolization}.
Subsequent efforts extend to broader domains,~\eg, houses~\citep{zhou-2019-architectural-lego}, Technic~\citep{xu-2019-computational-technic}, sketch arts~\citep{zhou-2023-lego-sketch-art}, and figurines~\citep{ge-2024-lego-figurines}.
Some recent learning-based methods
classify bricks~\citep{boinski2022howtosortthem, vidal2023brickognize}, ground instructions~\citep{wang2022translatinglego}, and predict assembly sequences~\citep{yan2025neuralassembler, guo2024treesba, chung2021brickbybrick, walsman2022breakandmake, walsman2024learningbuild}.
Very recently, ManualVLA~\citep{Gu_2026_CVPR} unifies multimodal manual generation with robotic actions.
Recent generative models further enable automatic \lego creation using diffusion-based~\citep{ge-2024-micro-buildings} and autoregressive approaches~\citep{pun-2025-brickgpt, ge-2025-lego-maker, xu-2025-lego-ace, kulits2026bricknet}.

Overall, existing works focus mainly on the \lego model geometry and the brick assemblies, largely overlooking the semantics.
In essence, \lego models are often created to mimic real objects, so local component parts in a \lego model usually represent certain objects or parts.
This work introduces the first segmentation framework for \lego models with a \lego segmentation dataset, showcasing various downstream applications enabled by our new framework.

\input{images/overview}

%% file: images/overview.tex
\begin{figure*}[!t]
    \centering
    \vspace*{-2mm}
    \includegraphics[width=0.99\linewidth]{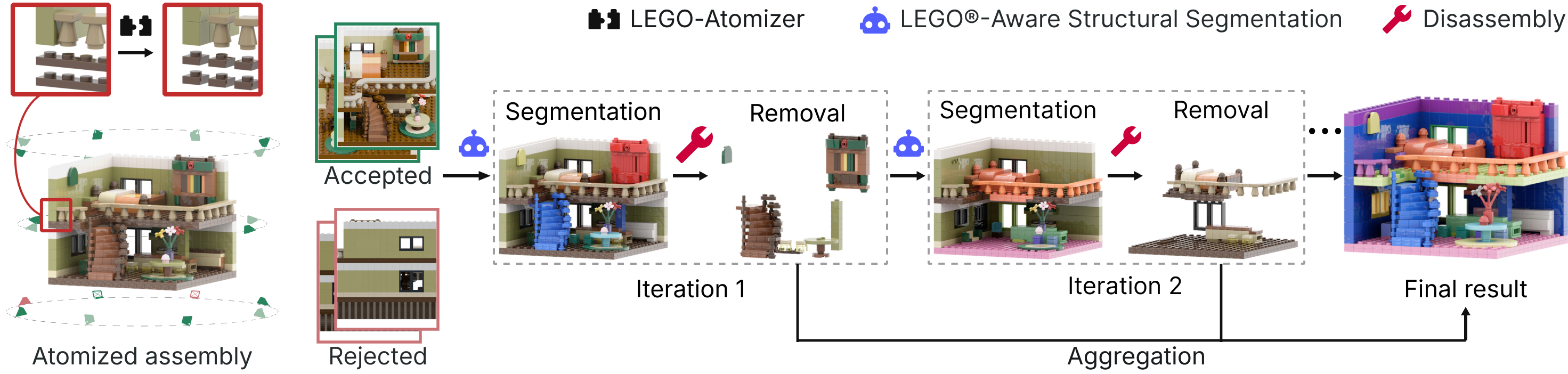}
    \vspace*{-2mm}
    \caption{
        Overview of \ourmethodnospace.
        Given an input \lego assembly, our generalized LEGO-Atomizer first decomposes bricks into atomized forms.
        Then, we query the MLLM to obtain reliable camera poses and segment the atomized assembly through a proposed Chain of Disassembly.
        At each iteration, we generate 2D masks on the rendered views, perform \legonospace-aware structural segmentation, and disassemble well-segmented parts based on multi-view consistency.
        Ultimately, we achieve the final \lego segmentation by aggregating the segmentation results across all iterations.
    }
    \label{fig:overview}
\end{figure*}

%% file: sec3_formulation.tex
\section{Atom-Level \lego Segmentation Formulation}

Conventional 3D segmentation decomposes a given object into parts or a given scene into objects by considering structures and semantics.
Often, the input is a 3D point cloud or mesh and we are tasked to assign a semantic label to each primitive,~\ie, a point or mesh face.
To extend this formulation to \lego segmentation, straightforward approaches include sampling the \lego model surface and segmenting it at point level, or directly assigning a label to each assembly primitive,~\ie, a brick.

However, both approaches have limitations.
While point-level segmentation allows leveraging existing 3D segmentation methods, its primitives are determined by sampling, thus overly fragmenting the \lego bricks.
So, the segmentation results cannot support downstream applications at the brick level.
On the other hand, brick-level segmentation is inherently ambiguous, since bricks may span adjacent semantic parts.
See,~\eg, the $2$$\times$$4$ plate in Figure~\ref{fig:connector_brick}(a); it spans across the wall (blue) and bottle rack (red).
This ambiguity affects downstream applications such as retrieving or removing an object from a scene,~\eg, removing the bottle rack in Figure~\ref{fig:connector_brick}(a) will leave a hole in the wall.

\input{images/connector_brick}
Therefore, we propose to formulate 3D \lego segmentation at atom level to resolve the brick-level ambiguity while retaining the connectivity and assemblability of parts.
An important observation is that larger \lego bricks can be divided into smaller ones,~\eg,
the $2$$\times$$4$ plate in Figure~\ref{fig:connector_brick}(a) can be divided into two $2$$\times$$2$ plates or eight $1$$\times$$1$ plates.
Thus, we propose to decompose bricks into the smallest non-decomposable \lego bricks, termed \emph{atoms}; see Figure~\ref{fig:atomization}.
By this means, we can preserve the geometry and connectivity of the original bricks and assign
a part label to each atom to delineate each semantic part at finer granularity while respecting the brick boundaries.
Further, labeled atoms can be merged back into larger bricks for retrieval, editing,~\etc

\input{images/atomization}

\paragraph*{Generalized LEGO-Atomizer.}

We cast brick atomization as an integer linear program (ILP) that
maps a target (decomposable) brick into a set of smaller bricks.
Figure~\ref{fig:atomization} shows examples across several brick families.
We describe the target brick by its occupied volume $V$ and locate all its exposed connecting regions~\ie, studs and tubes
\footnote{Studs are cylindrical protrusions on the surface of a brick, whereas tubes are hollow cylindrical structures within a brick that help grip the studs of another brick~\citep{christiansen1961toy}.}.
Then, we enumerate all possible valid placements of smaller bricks inside $V$ and use a binary variable $x_i$ to indicate whether the $i$-th placement is selected.
The ILP aims to find a maximal set of placements that fully covers volume $V$ without overlaps, while covering all the studs and tubes in the target brick.
If no feasible decomposition is found, the target brick is retained as a single atom.
To the best of our knowledge, this is the first generalized LEGO-Atomizer capable of decomposing diverse brick types in a unified formulation.
Also, we precompute atomization only once on each brick in the brick database.

\paragraph*{Atom-level Formulation for \lego Segmentation.}
Given a \lego model, our atomizer uses a table lookup to decompose each of its bricks into atoms, say $\mathcal{A}=\{a_i\}_{i=1}^{n}$.  Then, atom-level segmentation aims to assign a semantic part label $p_i$ to each atom $a_i$, so partitioning $\mathcal{A}$ into $m$ semantic parts, $\bar{\mathcal{P}}=\{P_j\}_{j=1}^{m}$.
The atomized representation serves
for semantic label assignment.

%% file: images/connector_brick.tex
\begin{wrapfigure}[10]{r}{0.50\columnwidth}
    \vspace{\dimexpr-\intextsep+8pt\relax}
    \centering
    \setlength{\abovecaptionskip}{2pt}
    \setlength{\belowcaptionskip}{0pt}
    \includegraphics[width=\linewidth]{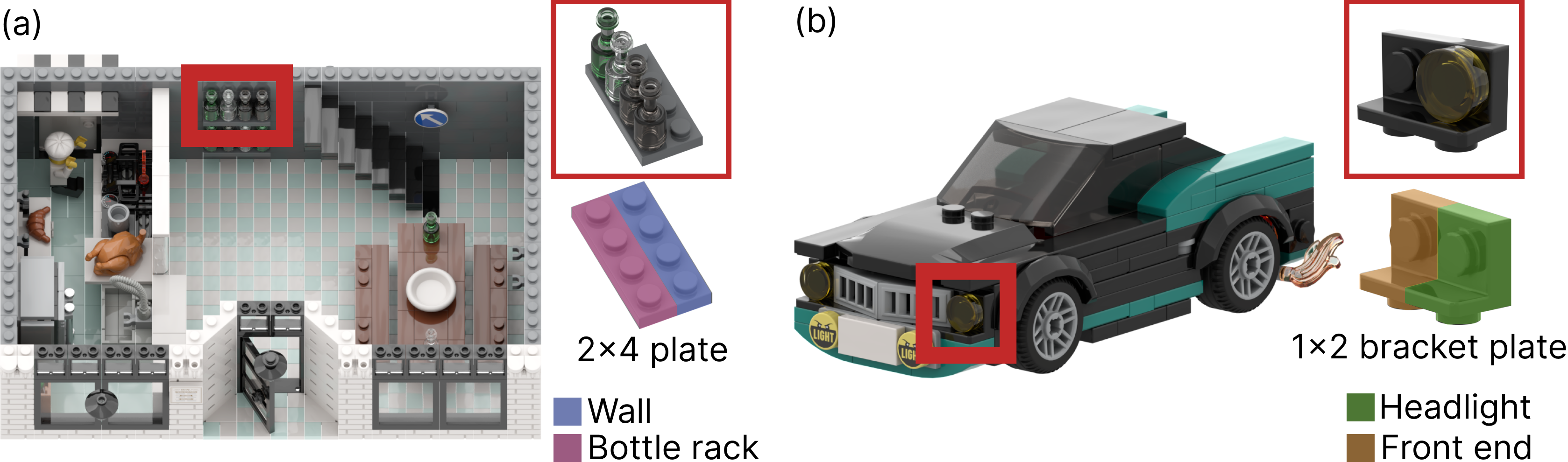}
    \caption{
        Brick-level segmentation is ambiguous for bricks crossing different parts.
        (a) The $2\times 4$ plate spans the wall and bottle rack.
        (b) The $1\times 2$ bracket plate spans the headlight and front end.
    }
    \label{fig:connector_brick}
\end{wrapfigure}

%% file: images/atomization.tex
\begin{wrapfigure}[12]{r}{0.50\columnwidth}
    \vspace{-\intextsep}
    \centering
    \setlength{\abovecaptionskip}{2pt}
    \setlength{\belowcaptionskip}{0pt}
    \includegraphics[width=\linewidth]{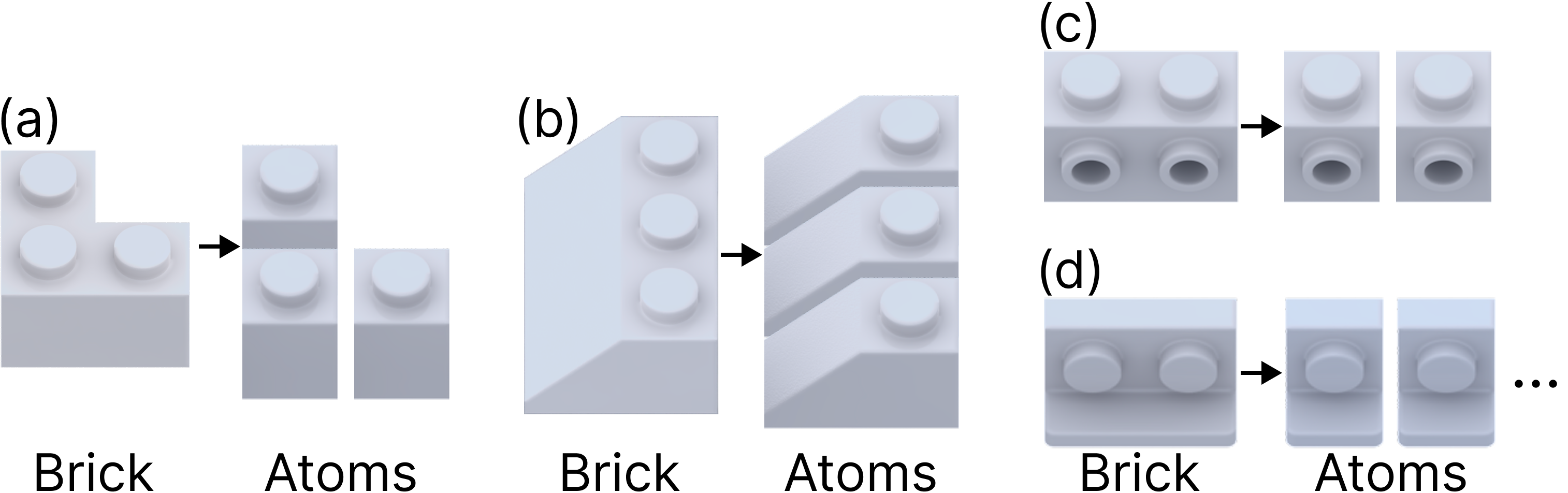}
    \caption{
        Atoms produced by our generalized LEGO-Atomizer on various brick types,~\eg, rectangular (a), slope (b), modified (c), and bracket (d); the atomization preserves the bricks' geometry and also the external connections (studs and tubes).
    }
    \label{fig:atomization}
\end{wrapfigure}

%% file: sec4_chain.tex
\section{\ourmethodnospace: Segmentation through Chain-of-Disassembly}

\input{images/method_comparison}

Existing approaches address open-world 3D segmentation either by lifting 2D masks to 3D or by directly applying a pretrained 3D segmentor.
Despite their great recent progress, it remains challenging to handle \lego models due to the discrete and occluded assembly structures.
Neither approach transfers cleanly to \lego models.
Lifting-based methods rely on 2D segmentation of visible surfaces and often miss occluded interior structures, whereas direct 3D segmentation tends to produce fragmented or over-smoothed predictions; see Figure~\ref{fig:method_comparison}.

We address these limitations with a
training-free Chain-of-Disassembly (CoD) method, \ourmethodnospace,
built around three components:
(i) joint semantic--structural segmentation that combines semantic reasoning of an MLLM with structural prior of an open-world 3D segmentor (Sec.~\ref{subsec:core1});
(ii) progressive removal of reliably segmented parts, exposing occluded structures (Sec.~\ref{subsec:core2}); and
(iii) an agentic feedback loop to assess intermediate results and adapt the input views (Sec.~\ref{subsec:core3}).

\subsection{\legonospace-Aware Structural Segmentation}
\label{subsec:core1}

We approach the \lego segmentation paradigm by complementarily using priors from MLLM and 3D segmentation models.
In detail, we have the following four steps:
(i) filter unreliable views and generate view-wise 2D masks via an MLLM,
(ii) lift the 2D mask from each view into atom-level groups,
(iii) merge these grouped atoms across views into global 3D proposals,
and (iv) sample 3D points belonging to these proposals to prompt a 3D segmentation model to label invisible atoms.

\vspace*{-2.5mm}
\paragraph*{Step 1: MLLM-Guided View Selection and 2D Segmentation.}

Since \lego models are abstract, their renderings from certain views may not be easily recognizable; see the rejected views in Figure~\ref{fig:overview} (left).
Using an ambiguous view may introduce noise
into the segmentation pipeline.
Hence, we render the input \lego model from 24 viewpoints and query the MLLM to predict an object category for each view; see Appendix for viewpoint sampling and query prompts.
Then, we perform majority voting over the recognizable predictions to determine the dominant category and reject the views whose prediction(s) do not agree.
To obtain a fixed set of twelve views for segmentation, if there are more than twelve views, we use farthest-point sampling to select the twelve views that are furthest away from each other; otherwise, if there are fewer than twelve views, we iteratively expand the set to twelve views by adding new view that maximizes its minimum angular distance to the existing viewing direction to ensure adequate visual evidence for the subsequent cross-view merging.
By then, we can obtain a set of semantically-consistent and spatially-diverse views, and
employ the same MLLM to generate a semantic mask for each view.

\vspace*{-2.5mm}
\paragraph*{Step 2: Lifting 2D Masks to Atom Groups.}
Each view of the \lego model has a generated 2D segmentation mask for different parts in this view, and each part has a unique part ID.
For each visible atom in each view, we use majority voting over all its visible projected pixels to determine the part ID of the atom.
Then, we group atoms of the same part ID, since they form parts in the \lego model.\par

\input{images/consistency}

\vspace*{-2.5mm}
\paragraph*{Step 3: Merging Grouped Atoms across Views.}
To combine grouped atoms across views, we construct a graph with one node per group, connecting two groups if they are from different views and their 3D bounding-box IoU exceeds $\tau$.
Leiden community detection is then employed to further merge the matched atom groups across views into communities, and the union of the groups in each community forms a global 3D proposal \(P\).\par

\vspace*{-2.5mm}
\paragraph*{Step 4: Proposal-prompted 3D Structural Segmentation.}
A merged proposal contains only visible atoms, so we use the merged proposals \(P\) to prompt a pretrained 3D segmentation model, P3-SAM~\citep{ma2025p3sam}, to label invisible atoms.
Given an atomized assembly \(\mathcal A\), we sample a point cloud \(X\) from all atom surfaces.
We select prompt points from the sampled points belonging to the proposals.
For each prompt, P3-SAM predicts the mask confidence to assign each point \(x\in X\) to the prompt.
Each point $x$ is assigned to the source proposal of the highest-scoring prompt if its confidence exceeds $\delta$; otherwise, $x$ remains unassigned.
Finally, atom labels are recovered by majority voting over the sampled points per atom.
Setting $\delta$$=$$0$ ensures that every atom receives a label.\par

See Appendix C.1 for step-by-step pseudocode of the \lego-aware structural segmentation.\par

\subsection{Progressive Multi-View Consistency-Guided Disassembly}\par
\label{subsec:core2}

For assemblies with heavily occluded or entirely invisible parts, a single pass may not segment the assembly reliably.\par
We exploit the assemblability of \lego models by iteratively detaching only reliable proposals based on multi-view consistency and passing the residual assembly to the next iteration.
Each detachment exposes previously hidden structure and reduces the complexity of the remaining segmentation problem, while retaining uncertain proposals prevents early errors from propagating down the chain.\par

As Figure~\ref{fig:consistency} illustrates, we estimate proposal reliability by examining the agreement across views.
For an atom \(a\), let \(\mathcal{V}(a)\) denote the set of views in which \(a\) is visible. Each visible view \(v_k\in\mathcal{V}(a)\) associates \(a\) with a global proposal, which we denote by \(\bar P_k(a)\).
The consistency score for assigning \(a\) to proposal \(P_i\) is defined as the fraction of visible views that agree with this assignment:
$$
s_i(a)=\frac{1}{|\mathcal V(a)|}
\sum_{v_k\in\mathcal V(a)}
\mathbf I[\bar P_k(a)=P_i],
$$
where $\mathbf I$ denotes the indicator function.
Each atom is then assigned to the proposal with the highest \(s_i(a)\).
We then compute the multi-view consistency of each proposal by averaging the consistency scores of its constituent atoms:
$
S_i=\frac{1}{|P_i|}
\sum_{a\in P_i}s_i(a).
$
Proposals with \(S_i>\theta\) are disassembled, where \(\theta\) is the reliability threshold.
The residual assembly is then passed to the next iteration.

\paragraph*{Aggregation and Termination.}
Let \({\mathcal P}^{\,t}\) denote the set of reliable parts detached at iteration \(t\).
After \(T\) iterations, we aggregate them to obtain the final segmentation
$
{\mathcal P}
=
\bigcup_{t=1}^{T}{\mathcal P}^{\,t}.
$
To keep the chain compact, after removing the reliably segmented proposals at each iteration, we terminate if fewer than five proposals remain or if the remaining proposals account for less than 20\% of the predicted proposals before removal.
In the final iteration, we set the
confidence threshold to \(\delta=0\), ensuring that every atom is assigned before aggregation.
See Appendix C.2 for pseudocode of the multi-view consistency-guided disassembly.

\subsection{Agentic \lego Segmentation Loop}
\label{subsec:core3}

Complex local structures may require denser view coverage to achieve reliable multi-view-consistent segmentation, whereas uniformly increasing the number of views substantially increases inference time.
To balance segmentation quality and computational efficiency, we introduce an optional agentic feedback loop that adds targeted viewpoints only where additional visual evidence is needed.
After each iteration, the MLLM jointly examines the rendered views and their predicted masks to assess whether the current segmentation is semantically and structurally plausible.
If the assessment identifies a poorly segmented region, the agent adds viewpoints targeted at that region and reruns the iteration; for example, an unreliable vehicle underside triggers additional views from below.

%% file: images/method_comparison.tex
\begin{wrapfigure}[11]{r}{0.50\columnwidth}
    \vspace{-\intextsep}
    \centering
    \setlength{\abovecaptionskip}{2pt}
    \setlength{\belowcaptionskip}{0pt}
    \includegraphics[width=\linewidth]{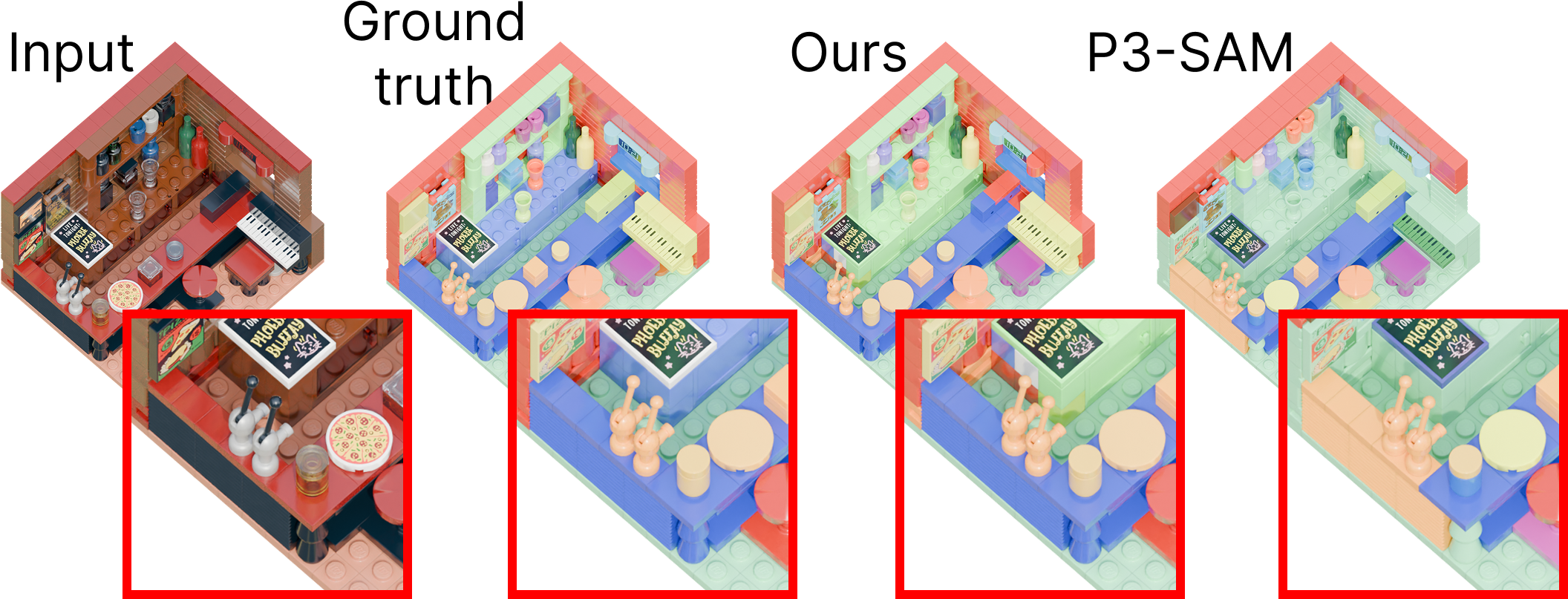}
    \caption{
        Directly applying the state-of-the-art model P3-SAM~\citep{ma2025p3sam} tends to produce fragmented or over-smoothed results, while \ourmethod can
        produce more coherent semantic parts.
    }
    \label{fig:method_comparison}
\end{wrapfigure}

%% file: images/consistency.tex
\begin{wrapfigure}{r}{0.50\columnwidth}
    \vspace{\dimexpr-\intextsep+2pt\relax}
    \centering
    \setlength{\abovecaptionskip}{2pt}
    \setlength{\belowcaptionskip}{0pt}
    \includegraphics[width=\linewidth]{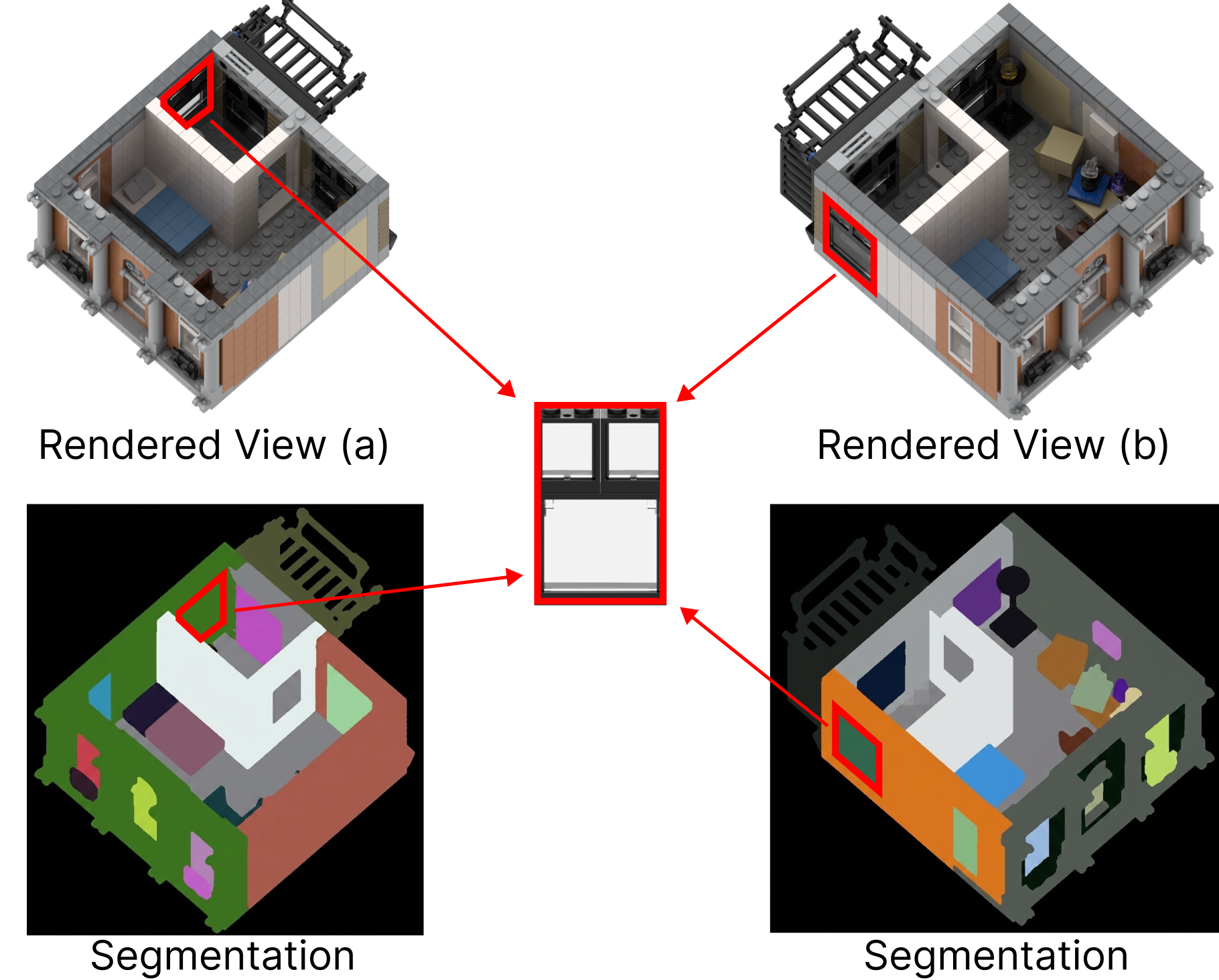}
    \caption{
        The multi-view consistency mechanism.
        We measure the reliability of a proposal by checking the consistency of segmentation maps produced by the MLLM, filtering out unreliable ones before the disassembly,~\eg, the same window marked in red is assigned to different semantic parts. In view (a), it is merged with the wall, but in view (b), it is segmented as an individual part. This inconsistency indicates that the segmentation is unreliable,~\ie, not ready for disassembly.
    }
    \label{fig:consistency}
\end{wrapfigure}

%% file: sec5_data_and_train.tex
\section{\ourmethodflashnospace}

\ourmethod produces high-quality segmentation results, but its iterative pipeline requires relatively long inference time.
To achieve a better trade-off between segmentation quality and inference efficiency, we propose \ourmethodflashnospace, distilling the predictions of \ourmethod into an end-to-end \legonospace-native segmentation model.
Specifically, we use \ourmethod as an offline annotation engine to generate atom-level pseudo-labels, and design a lightweight residual adapter and an atom-level segmentation head that are tailored to the discrete nature of \lego assemblies.
\ourmethodflash substantially reduces inference time while achieving comparable segmentation quality.

\subsection{Annotation Engine through \ourmethodnospace}
We collect \lego models from BrickNet~\citep{kulits2026bricknet}, the LDraw Official Model Repository (OMR)~\citep{ldraw_omr}, and our in-house designs.
To ensure the data quality, we preprocess the data with four operations:
(i) filtering out models with inter-brick collisions;
(ii) canonicalizing model orientations to ensure upright poses for view rendering;
(iii) splitting models with multiple disconnected components into separate models; and
(iv) removing duplicate models.
After preprocessing, we obtain 4{,}000 models and apply \ourmethod to generate atom-level part pseudo-labels.
The obtained training set contains 737{,}349 bricks, 1{,}857{,}904 atoms, and 67{,}466 parts.

\subsection{\ourmethodflashnospace: End-to-End \lego Segmentation}

As \lego models are intrinsically composed of discrete atoms with explicit structural boundaries instead of continuous point or mesh representations, based on the general 3D segmentation model~\citep{ma2025p3sam} architecture, we present \ourmethodflash by introducing two lightweight adaptations tailored to \lego assemblies.
First, a zero-initialized residual adapter learns \legonospace-specific representations while preserving general geometric priors.
Second, an atom-level segmentation head aggregates point features within each atom and directly predicts atom-level masks.

\vspace*{-2mm}
\paragraph*{\lego Adapter.}
\ourmethodflash adopts the architecture of P3-SAM~\citep{ma2025p3sam}, consisting of a pretrained point-cloud encoder, Sonata~\citep{wu2025sonata}, and a mask decoder.
We sample points from the surfaces of all atoms, including both exterior and interior atoms, and feed the resulting point cloud to the encoder.
To preserve general 3D geometric priors while learning \legonospace-specific representations, we insert trainable residual adapters into both the point-cloud encoder and mask decoder.
For an intermediate feature $\mathbf{z}$, an adapter takes the form
$$
\mathrm{Ada}(\mathbf{z})
=
\mathbf{z}
+
s W_{\mathrm{up}}
\left(
\sigma\left(
W_{\mathrm{down}}(\mathbf{z})
\right)
\right),
$$
where $\mathrm{Ada}$ denotes the residual adapter, $W_{\mathrm{down}}$ and $W_{\mathrm{up}}$ are two linear layers, $\sigma$ denotes GELU, and $s$ is a learnable residual scale.
We initialize $W_{\mathrm{up}}$ to zero, making the adapter an identity mapping.
Thus, the model starts from the pretrained representation while gradually adapting to \lego space.

\vspace*{-2mm}
\paragraph*{Atom-level Segmentation Head.}

A conventional point-wise decoder may assign inconsistent predictions to points belonging to the same atom, producing fragmented results.
To impose atom boundary priors, we build the atom-level segmentation head by introducing an atom pooling module between point feature extraction and mask decoding.
Concretely, let \(\mathcal I_a\) denote the index set of sampled points belonging to atom \(a\). For each \(i\in\mathcal I_a\), let \(\mathbf f_i\) and \(\mathbf x_i\) denote the feature vector and 3D coordinates of the corresponding point, respectively. We compute the pooled feature \(\bar{\mathbf f}_a\) and mean coordinates \(\bar{\mathbf x}_a\) of atom \(a\) as
\[
\bar{\mathbf f}_a
=\frac{1}{|\mathcal I_a|}
\sum_{i\in\mathcal I_a}\mathbf f_i,
\qquad
\bar{\mathbf x}_a
=\frac{1}{|\mathcal I_a|}
\sum_{i\in\mathcal I_a}\mathbf x_i.
\]
The pooled atom token $(\bar{\mathbf{f}}_a,\bar{\mathbf{x}}_a)$ is fed into the mask decoder, which predicts one mask logit for each atom and converts the logits into the final atom-level mask.
Aggregating the decoder input from points to atoms not only ensures atom consistency but also substantially improves the efficiency.

\vspace*{-2mm}
\paragraph*{Training Objective.}
We train the model with Dice and Focal losses for mask prediction and an MSE loss for confidence estimation:
\[
\mathcal{L}
=
\mathcal{L}_{\mathrm{Dice}}(\hat{\mathbf m},\mathbf m)
+
\mathcal{L}_{\mathrm{Focal}}(\hat{\mathbf m},\mathbf m)
+
\mathrm{MSE}\!\left(
\hat c,\mathrm{IoU}(\hat{\mathbf m},\mathbf m)
\right),
\]
where $\hat{\mathbf m}$ and $\mathbf m$ denote the predicted and ground-truth masks, respectively, and $\hat c$ is the predicted confidence score trained to estimate their IoU.

\vspace*{-2mm}
\paragraph*{Inference.}
\ourmethodflash follows the overall inference pipeline of P3-SAM, including surface sampling, prompt sampling, feature extraction, mask decoding, non-maximum suppression (NMS), conflict resolution, and completion of uncovered regions, with key adaptations for atom-level segmentation.
For prompt sampling, we select up to 400 distinct atoms using farthest point sampling (FPS) on their centroids and choose one representative point per atom.
For each prompt point, \ourmethodflash predicts an atom-level mask and its estimated IoU score.
We then apply NMS to remove redundant masks.
Overlapping atom assignments are resolved by prioritizing smaller masks.
Finally, we construct an atom-adjacency graph based on physical contact, assign new part labels to sufficiently large connected components of uncovered atoms, and iteratively label the remaining atoms through majority voting among their labeled neighbors.
Detailed step-by-step procedures are provided in the Appendix.

%% file: sec6_experiment.tex
\section{Experiments}

\subsection{\ourmethodnospace Bench}
Given the scarcity of semantic \lego data, no high-quality public benchmark for \lego segmentation is currently available.
We therefore built \ourmethodnospace Bench, the first dataset for \lego segmentation, covering a broad range of common \lego categories with instance annotations at atom level.
We identified ten major categories commonly appearing in \lego designs: indoor scenes, human-shaped figurines, animals, cars, ships, planes, spaceships, botanicals, houses, and micro buildings.
In total, the dataset contains 300 models: 100 indoor scenes, 100 human-shaped figurines, and 100 models from eight other categories.
For the third group, we collected 12-13 models per category to ensure category diversity.
We recruited two professional \lego designers to segment the \lego models into semantically-coherent parts and annotate each part with a text label.
\space To ensure annotation consistency, we adopt the following strategies.
First, we predefine a part vocabulary for each \lego model category for the designers to follow when they annotate the models. For example, for indoor scenes, the vocabulary includes windows, doors, walls, furniture, \etc, and for cars, the vocabulary includes wheels, lights, fenders, and windshields.
Each part type is accompanied by its name, description, and example \lego models for reference.
Second, we avoid the hierarchical part annotations in the vocabulary for granularity consistency. For instance, since a table is defined as a part, its leg is not treated as a separate part.
Third, a designer can propose a new part type when encountering one that is not covered by the existing vocabulary. We then add the proposed part type, together with its description and example LEGO models, to the vocabulary, which the other designer subsequently follows.
After the initial annotation, the two designers cross-review each other's results to ensure compliance with the part definitions.
Finally, the authors review all segmentation results for consistency.
\space After annotation, \ourmethodnospace Bench contains 133{,}211 bricks (347{,}831 atoms after atomization) and 6{,}420 part annotations.

\subsection{Implementation Details}
For LEGO-Atomizer, we solve the ILP for atomization using the HiGHS~\citep{huangfu2018highs} solver.
For \ourmethodnospace, we use the open-source MLLM HunyuanImage-3.0-Instruct~\citep{cao2025hunyuanimage} for rendered-view selection and view-wise 2D mask generation.
For \ourmethodflashnospace, we initialize from P3-SAM and Sonata and train lightweight residual adapters while keeping the pretrained backbone frozen.
Training takes approximately 40 hours on one NVIDIA H200 GPU.
Additional implementation details and hyperparameters are provided in Appendix.

\input{images/qualitative_comparison}

\input{tables/comparison}

\subsection{Evaluation}

\paragraph*{Experimental Setting.}
We compare our method with state-of-the-art 3D segmentation models as baselines, including SAMesh~\citep{tang2024samesh}, P3-SAM~\citep{ma2025p3sam}, PartField~\citep{Liu_2025_ICCV}, PartSAM~\citep{zhu2026partsam}, and GeoSAM2~\citep{deng2026geosam2}.
Each baseline is applied with its recommended best practice.
\space To assess the effect of in-domain supervision, we additionally include a \legonospace-adapted P3-SAM, fine-tuned on the same 4,000 pseudo-labeled models used to train \ourmethodflashnospace.

We evaluate segmentation quality using two complementary metrics: mean axis-aligned bounding-box IoU (aabbIoU) and mean atom-set IoU (asIoU).
The former measures the overlap between the bounding boxes of predicted and ground-truth parts, whereas the latter directly measures the atom set accuracy.
For each metric, we independently establish one-to-one correspondences between predicted and ground-truth parts using Hungarian matching.
We additionally report precision, recall, and F1 score for both metrics, counting a matched pair as a true positive if its corresponding IoU is at least 0.3.
Precision and recall measure the proportions of correctly matched parts among all predicted and ground-truth parts, respectively, while F1 is their harmonic mean.

\vspace*{-2mm}
\paragraph*{Quantitative Evaluation.}
Table~\ref{tab:comparison} reports aabbIoU, asIoU, and inference runtime for all evaluated methods.
Both our methods consistently outperform the baselines and generalize well across diverse \lego categories.
Notably, \ourmethod performs particularly well on structurally complex categories, such as indoor scenes, benefiting from its iterative segmentation pipeline, while \ourmethodflash substantially reduces inference time through an efficient end-to-end design.

\vspace*{-2mm}
\paragraph*{Qualitative Evaluation.}
Figure~\ref{fig:qualitative_comparison} visually compares our methods and baselines.
Both \ourmethod and \ourmethodflash consistently segment coherent semantic parts across diverse \lego models and closely match the ground-truth decompositions made by human designers.
Particularly, through Chain of Disassembly, \ourmethod can robustly segment heavily occluded objects like floor, wall and furniture in indoor scenes,
while \ourmethodflash retains similar visual quality with substantially reduced inference time.
See the Appendix and our webpage for more visual results.

\input{tables/ablation_study}

\vspace*{-2mm}
\paragraph*{Ablation study.}

Table~\ref{tab:ablation} ablates the key components of \ourmethod and \ourmethodflashnospace.
For \ourmethodnospace, removing either proposal-prompted 3D structural segmentation or Chain of Disassembly (CoD) substantially degrades the segmentation quality.
The former predicts complete structures, whereas the latter progressively reveals occluded structures.
For \ourmethodflashnospace, we separately ablate the \lego adapter and atom-level segmentation head, training both variants on the same pseudo-labeled data.
Since \lego adapter preserves the geometric priors from P3-SAM and atom head ensures the consistency within atoms, both components help improve the segmentation quality.\par

\input{tables/comparison_visibility}

\paragraph*{Visibility-Aware Evaluation.}
To evaluate segmentation performance on occluded structures and assess the effectiveness of our Chain of Disassembly (CoD),
we partition the atoms into visible atoms $\mathcal{A}_{\mathrm{vis}}$, which are visible in at least one of the 12 initially selected views, and invisible atoms $\mathcal{A}_{\mathrm{inv}}=\mathcal{A}\setminus\mathcal{A}_{\mathrm{vis}}$.
We then compute atom-set IoU separately on the two subsets, obtaining asIoU$^{\mathrm{vis}}$ and asIoU$^{\mathrm{inv}}$.
Table~\ref{tab:visibility_evaluation} reports the visibility-aware results on the full benchmark.
The lifting-based baselines (SAMesh and GeoSAM2) achieve higher asIoU$^{\mathrm{vis}}$ than asIoU$^{\mathrm{inv}}$, reflecting their reliance on rendered views and 2D segmentation.
In contrast, feedforward 3D segmentation methods (PartField, P3-SAM, and PartSAM) achieve higher asIoU$^{\mathrm{inv}}$, benefiting from their learned 3D structural priors.
Both our methods outperform all baselines on visible and invisible atoms.
In particular, \ourmethod mitigates the limitations of view-based segmentation through CoD, which progressively exposes occluded structures and enables more accurate segmentation of initially invisible atoms.\par

\subsection{Applications}
We showcase three downstream applications in Figure~\ref{fig:teaser}. Additional details are provided in Appendix.

\noindent
{\em (i) Semantic-aware Instruction Generation.} \
Given a segmented \lego model, we generate semantic-aware assembly instructions by assembling local semantic groups separately and attaching them to the main body, following the practice in human-designed instructions in official \lego products.

\noindent
{\em (ii) Text-guided Grounding.} \
Given a text query and a \lego model, we use an MLLM to identify the target part in a reference view and associate it with the segmentation produced by \ourmethodnospace.

\noindent
{\em (iii) Object/Part Retrieval and Replacement.} \
We build a reusable semantic part library from segmented \lego models, enabling text-based retrieval of objects and parts.
Retrieved parts can further be used for replacement when the insertion is compatible and does not introduce collisions.

%% file: images/qualitative_comparison.tex
\begin{figure*}[!t]
    \centering
    \includegraphics[width=0.91\linewidth]{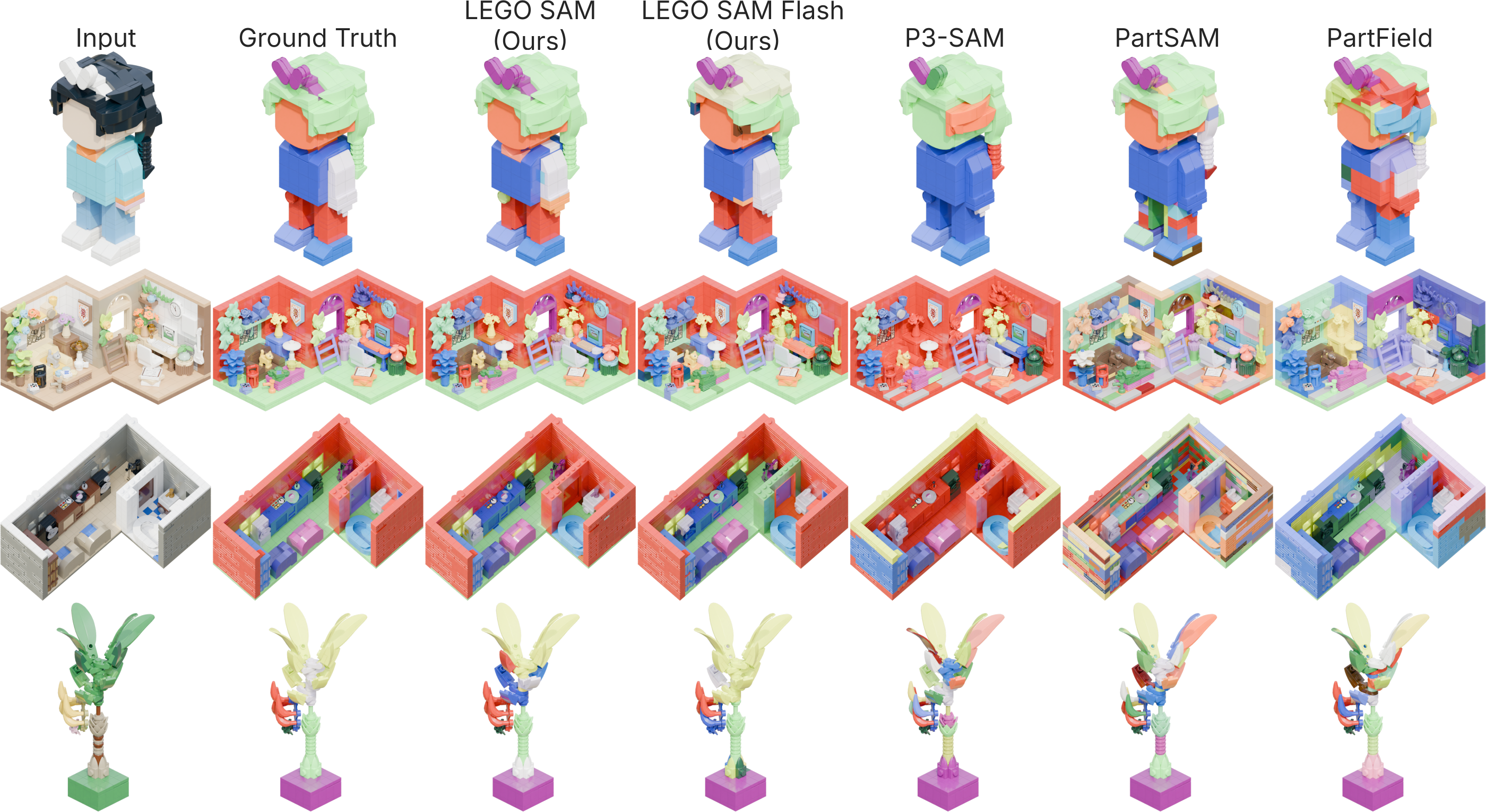}
    \caption{
        Visual comparison between our methods and baselines.
        Both  \ourmethodnospace{} and \ourmethodflashnospace{} can more accurately segment objects and parts in these \lego models.
        Please refer to the webpage submitted in the supplemental materials for interactive visualization of our results.
    }
    \label{fig:qualitative_comparison}
\end{figure*}

%% file: tables/comparison.tex
\begin{table}[t]
\centering
\caption{
Quantitative comparison with baseline 3D shape segmentation methods.
We report mean axis-aligned bounding-box IoU (aabbIoU) and mean atom-set IoU (asIoU), both expressed as percentages (\%).
Full results, including F1 scores, precision, and recall, are provided in the Appendix.
\best{Dark blue} indicates the best result, whereas \second{light blue} indicates the second-best result.
}
\label{tab:comparison}
\footnotesize
\setlength{\tabcolsep}{0.8pt}
\renewcommand{\arraystretch}{1.15}

\begin{tabular*}{\textwidth}{@{\extracolsep{\fill}}lc*{8}{c}@{}}
\toprule
\multirow{2}{*}{Method}
& \multirow{2}{*}{Runtime$\downarrow$}
& \multicolumn{2}{c}{Overall}
& \multicolumn{2}{c}{Figurines}
& \multicolumn{2}{c}{Indoor Scenes}
& \multicolumn{2}{c}{Others} \\
\cmidrule(lr){3-4}
\cmidrule(lr){5-6}
\cmidrule(lr){7-8}
\cmidrule(l){9-10}

&
& aabbIoU$\uparrow$
& asIoU$\uparrow$
& aabbIoU$\uparrow$
& asIoU$\uparrow$
& aabbIoU$\uparrow$
& asIoU$\uparrow$
& aabbIoU$\uparrow$
& asIoU$\uparrow$ \\

\midrule

SAMesh
& $\sim$7 min
& 20.24 & 23.17
& 23.53 & 18.62
& 18.30 & 23.50
& 18.90 & 27.40 \\

GeoSAM2
& $\sim$30 s
& 10.02 & 13.03
& 12.51 & 13.72
& 10.54 & 13.41
& 7.01 & 11.96 \\

PartField
& $\sim$10 s
& 27.12 & 27.89
& 35.13 & 36.48
& 22.59 & 21.63
& 23.64 & 25.56 \\

P3-SAM
& \second{$\sim$8 s}
& 32.24 & 36.21
& 41.57 & 46.35
& 29.31 & 31.67
& 25.84 & 30.61 \\

PartSAM
& $\sim$12 s
& 36.22 & 38.45
& 48.10 & 45.96
& 31.15 & 34.02
& 29.40 & 35.36 \\

\legonospace-adapted P3-SAM
& \second{$\sim$8 s}
& 46.11 & 47.05
& 61.17 & 64.03
& 44.06 & 43.61
& 33.11 & 33.51 \\

\midrule

\ourmethodflash (ours)
& \best{$\sim$6 s}
& \second{66.69} & \best{62.83}
& \best{85.92} & \best{84.31}
& \second{58.51} & \second{56.91}
& \second{55.64} & \second{47.26} \\

\ourmethod (ours)
& $\sim$17 min
& \best{67.40} & \second{61.41}
& \second{71.45} & \second{68.65}
& \best{69.57} & \best{61.54}
& \best{61.18} & \best{54.05} \\

\bottomrule
\end{tabular*}
\end{table}

%% file: tables/ablation_study.tex
\begin{wraptable}[15]{r}{0.5\columnwidth}
    \vspace{-\intextsep}
    \centering
    \setlength{\abovecaptionskip}{0pt}
    \setlength{\belowcaptionskip}{2pt}

    \caption{
        Component ablations of \ourmethodnospace{}
        and \ourmethodflashnospace.
        Seg.: proposal-prompted segmentation;
        CoD: Chain of Disassembly.
        We report aabbIoU, asIoU, and their corresponding F1 scores (aabbF1 and asF1).
    }
    \label{tab:ablation}

    \footnotesize
    \setlength{\tabcolsep}{1.8pt}
    \renewcommand{\arraystretch}{1.08}

    \begin{tabularx}{\linewidth}{
        @{}>{\raggedright\arraybackslash}Xcccc@{}
    }
        \toprule
        Method
        & aabbIoU$\uparrow$
        & aabbF1$\uparrow$
        & asIoU$\uparrow$
        & asF1$\uparrow$ \\
        \midrule

        w/o Seg.
        & 29.61 & 29.02 & 27.75 & 30.04 \\

        w/o CoD
        & 57.04 & 37.88 & 54.11 & 39.05 \\

        \ourmethodnospace
        & \textbf{67.40}
        & \textbf{42.11}
        & \textbf{61.41} & \textbf{48.35 }\\

        \midrule

        w/o adapter
        & 57.41 & 32.80 & 56.72 & 34.42 \\

        w/o atom head
        & 52.83 & 32.03 & 53.36 & 34.12 \\

        \ourmethodflashnospace
        & \textbf{66.69}
        & \textbf{44.41}
        & \textbf{62.83} & \textbf{48.90} \\

        \bottomrule
    \end{tabularx}
\end{wraptable}

%% file: tables/comparison_visibility.tex
\Needspace{15\baselineskip}
\begin{wraptable}[15]{r}{0.5\columnwidth}
    \centering
    \setlength{\abovecaptionskip}{0pt}
    \setlength{\belowcaptionskip}{2pt}
    \caption{
        Comparison of atom-set IoU (asIoU) on visible and invisible atoms.
        \best{Dark blue} and \second{light blue} indicate the best and second-best results.
    }
    \label{tab:visibility_evaluation}

    \footnotesize
    \setlength{\tabcolsep}{1.8pt}
    \renewcommand{\arraystretch}{1.08}

    \begin{tabular*}{\linewidth}{@{}l@{\extracolsep{\fill}}c@{\extracolsep{\fill}}r@{}}
        \toprule
        Method
        & asIoU$^{vis}$$\uparrow$ & asIoU$^{inv}$$\uparrow$ \\
        \midrule

        SAMesh
        & 24.17 & 13.88 \\

        GeoSAM2
        & 25.68 & 13.52 \\

        PartField
        & 28.83 & 42.33 \\

        P3-SAM
        & 36.45 & 47.44 \\

        PartSAM
        & 40.50 & 49.05 \\

        \legonospace-adapted P3-SAM
        & 44.47 & 53.41 \\

        \midrule

        \ourmethodflash (ours)
        & \second{59.80} & \best{60.58} \\

        \ourmethod (ours)
        & \best{60.13} & \second{57.05} \\

        \bottomrule
    \end{tabular*}
\end{wraptable}

%% file: sec7_conclusion.tex
\section{Conclusion}

We presented \ourmethodnospace, the first framework for segmenting 3D \lego models into semantic parts.
Through our atomization formulation and Chain of Disassembly method, \ourmethod iteratively segments objects and parts, despite occlusion and complex part relations.
We also introduce \ourmethodflash for fast end-to-end segmentation.
Further, we build \ourmethodnospace Bench, the first \lego segmentation benchmark with manual annotations.
Beyond improving segmentation accuracy over state-of-the-art
3D segmentation models, \ourmethod introduces semantic information to \lego modeling and opens new possibilities for a variety of assembly-aware downstream applications.

\paragraph*{Future Work.}
Although our framework is designed for \lego assemblies, its underlying principles may generalize to other assembly data, such as robotic construction kits and mechanical CAD assemblies.
In particular, atom-level segmentation and Chain of Disassembly could benefit assemblies with discrete components, heavy occlusion, and complex part relationships, while the general visual understanding of pretrained MLLMs may reduce the reliance on domain-specific annotations.
For \ourmethodflashnospace, improving segmentation accuracy on structurally complex assemblies remains an important direction.
We plan to explore advanced distillation techniques, such as confidence-aware distillation and complexity-aware importance sampling, to better leverage pseudo-labeled training data.
Beyond segmentation, integrating \ourmethod with existing \lego generative models could enable semantic part-aware generation and end-to-end editing of \lego assemblies.

\paragraph*{Discussions.}
Please refer to the Appendix for comprehensive method analysis and additional discussions, including implementation details, additional results, and applications.

%% file: bibliography.bib
@misc{lego_group_system,
  author       = {{The \lego Group}},
  title        = {\lego System in Play},
  year         = {n.d.},
  howpublished = {\url{https://www.lego.com/en-us/history/articles/lego-system-in-play}},
  note         = {Accessed September 26, 2026},
}

@inproceedings{gower-1998-Lego,
  author       = {Gower, Rebecca A. H. and Heydtmann, Agnes E. and Petersen, Henrik G.},
  title        = {{LEGO}: Automated Model Construction},
  booktitle    = {32nd European Study Group with Industry - Final Report},
  pages        = {81--94},
  year         = {1998},
}

@inproceedings{testuz-2013-automatic,
  author       = {Testuz, Romain and Schwartzburg, Yuliy and Pauly, Mark},
  title        = {Automatic Generation of Constructable Brick Sculptures},
  booktitle    = {Eurographics 2013 - Short Papers},
  pages        = {81--84},
  year         = {2013},
}

@article{luo-2015-legolization,
  author       = {Luo, Sheng-Jie and Yue, Yonghao and Huang, Chun-Kai and Chung, Yu-Huan and Imai, Sei and Nishita, Tomoyuki and Chen, Bing-Yu},
  title        = {Legolization: Optimizing {LEGO} Designs},
  journal      = {ACM Transactions on Graphics (SIGGRAPH Asia 2015)},
  volume       = {34},
  number       = {6},
  pages        = {1--12},
  year         = {2015},
}

@inproceedings{wang2022translatinglego,
  author       = {Wang, Ruocheng and Zhang, Yunzhi and Mao, Jiayuan and Cheng, Chin-Yi and Wu, Jiajun},
  title        = {Translating a Visual {LEGO} Manual to a Machine-Executable Plan},
  booktitle    = {Proceedings of the European Conference on Computer Vision (ECCV)},
  pages        = {677--694},
  year         = {2022},
}

@article{vidal2023brickognize,
  author       = {Vidal, Joel and Vallicrosa, Guillem and Mart{\'i}, Robert and Barnada, Marc},
  title        = {Brickognize: Applying Photo-Realistic Image Synthesis for {LEGO} Bricks Recognition with Limited Data},
  journal      = {Sensors},
  volume       = {23},
  number       = {4},
  pages        = {1898},
  year         = {2023},
}

@inproceedings{yan2025neuralassembler,
  author       = {Yan, Hongyu and Mu, Yadong},
  title        = {Neural Assembler: Learning to Generate Fine-Grained Robotic Assembly Instructions from Multi-View Images},
  booktitle    = {Proceedings of the AAAI Conference on Artificial Intelligence (AAAI)},
  volume       = {39},
  pages        = {14717--14725},
  year         = {2025},
}

@inproceedings{Gu_2026_CVPR,
  author       = {Gu, Chenyang and Liu, Jiaming and Chen, Hao and Huang, Runzhong and Wuwu, Qingpo and Li, Xiaoqi and Liu, Zhuoyang and Li, Ying and Zhang, Renrui and Jia, Peng and Heng, Pheng-Ann and Zhang, Shanghang},
  title        = {From Manuals to Actions: A Unified {VLA} Model for Chain-of-Thought Manual Generation and Robotic Manipulation},
  booktitle    = {Proceedings of the IEEE/CVF Conference on Computer Vision and Pattern Recognition (CVPR)},
  pages        = {13540--13552},
  month        = {June},
  year         = {2026},
}

@article{ge-2024-micro-buildings,
  author       = {Ge, Jiahao and Zhou, Mingjun and Fu, Chi-Wing},
  title        = {Learn to Create Simple {LEGO} Micro Buildings},
  journal      = {ACM Transactions on Graphics (SIGGRAPH Asia 2024)},
  volume       = {43},
  number       = {6},
  pages        = {1--13},
  year         = {2024},
}

@inproceedings{pun-2025-brickgpt,
  author       = {Pun, Ava and Deng, Kangle and Liu, Ruixuan and Ramanan, Deva and Liu, Changliu and Zhu, Jun-Yan},
  title        = {Generating Physically Stable and Buildable Brick Structures from Text},
  booktitle    = {Proceedings of the IEEE/CVF International Conference on Computer Vision (ICCV)},
  pages        = {14798--14809},
  month        = {October},
  year         = {2025},
}

@inproceedings{xu-2025-lego-ace,
  author       = {Xu, Hao and Zhang, Yuqing and Wu, Yiqian and Zheng, Xinyang and Liu, Yutao and Tang, Xiangjun and Yang, Yunhan and Liang, Ding and Liu, Yingtian and Guo, Yuanchen and Cao, Yanpei and Jin, Xiaogang},
  title        = {{LegoACE}: Autoregressive Construction Engine for Expressive {LEGO} Assemblies},
  booktitle    = {Proceedings of the SIGGRAPH Asia 2025 Conference Papers},
  pages        = {1--11},
  month        = {December},
  year         = {2025},
}

@inproceedings{kulits2026bricknet,
  author       = {Kulits, Peter and Schmid, Cordelia},
  title        = {{BrickNet}: Graph-Backed Generative Brick Assembly},
  booktitle    = {Proceedings of the IEEE/CVF Conference on Computer Vision and Pattern Recognition (CVPR)},
  pages        = {39252--39261},
  month        = {June},
  year         = {2026},
}

@inproceedings{deng2026geosam2,
  author       = {Deng, Ken and Yang, Yunhan and Sun, Jingxiang and Liu, Xihui and Liu, Yebin and Liang, Ding and Cao, Yan-Pei},
  title        = {{GeoSAM2}: Unleashing the Power of {SAM2} for {3D} Part Segmentation},
  booktitle    = {Proceedings of the IEEE/CVF Conference on Computer Vision and Pattern Recognition (CVPR)},
  pages        = {6367--6376},
  month        = {June},
  year         = {2026},
}

@article{tang2024samesh,
  author       = {Tang, George and Zhao, William and Ford, Logan and Benhaim, David and Zhang, Paul},
  title        = {Segment Any Mesh},
  journal      = {arXiv preprint arXiv:2408.13679v2},
  year         = {2025},
  note         = {Version 2, March 9, 2025; first released in 2024},
}

@inproceedings{ma2025p3sam,
  author       = {Ma, Changfeng and Li, Yang and Yan, Xinhao and Xu, Jiachen and Yang, Yunhan and Wang, Chunshi and Zhao, Zibo and Guo, Yanwen and Chen, Zhuo and Guo, Chunchao},
  title        = {{P$^3$-SAM}: Native {3D} Part Segmentation},
  booktitle    = {Proceedings of the European Conference on Computer Vision (ECCV)},
  month        = {September},
  year         = {2026},
}

@inproceedings{Liu_2025_ICCV,
  author       = {Liu, Minghua and Uy, Mikaela Angelina and Xiang, Donglai and Su, Hao and Fidler, Sanja and Sharp, Nicholas and Gao, Jun},
  title        = {{PartField}: Learning {3D} Feature Fields for Part Segmentation and Beyond},
  booktitle    = {Proceedings of the IEEE/CVF International Conference on Computer Vision (ICCV)},
  pages        = {9704--9715},
  month        = {October},
  year         = {2025},
}

@inproceedings{qi2017pointnet,
  author       = {Qi, Charles R. and Su, Hao and Mo, Kaichun and Guibas, Leonidas J.},
  title        = {{PointNet}: Deep Learning on Point Sets for {3D} Classification and Segmentation},
  booktitle    = {Proceedings of the IEEE Conference on Computer Vision and Pattern Recognition (CVPR)},
  pages        = {652--660},
  month        = {July},
  year         = {2017},
}

@inproceedings{qi2017pointnetpp,
  author       = {Qi, Charles Ruizhongtai and Yi, Li and Su, Hao and Guibas, Leonidas J.},
  title        = {{PointNet++}: Deep Hierarchical Feature Learning on Point Sets in a Metric Space},
  booktitle    = {Advances in Neural Information Processing Systems (NIPS)},
  volume       = {30},
  pages        = {5099--5108},
  year         = {2017},
}

@article{wang2019dgcnn,
  author       = {Wang, Yue and Sun, Yongbin and Liu, Ziwei and Sarma, Sanjay E. and Bronstein, Michael M. and Solomon, Justin M.},
  title        = {Dynamic Graph {CNN} for Learning on Point Clouds},
  journal      = {ACM Transactions on Graphics},
  volume       = {38},
  number       = {5},
  pages        = {1--12},
  year         = {2019},
}

@inproceedings{zhao2021pointtransformer,
  author       = {Zhao, Hengshuang and Jiang, Li and Jia, Jiaya and Torr, Philip H. S. and Koltun, Vladlen},
  title        = {{Point Transformer}},
  booktitle    = {Proceedings of the IEEE/CVF International Conference on Computer Vision (ICCV)},
  pages        = {16259--16268},
  month        = {October},
  year         = {2021},
}

@inproceedings{wu2024ptv3,
  author       = {Wu, Xiaoyang and Jiang, Li and Wang, Peng-Shuai and Liu, Zhijian and Liu, Xihui and Qiao, Yu and Ouyang, Wanli and He, Tong and Zhao, Hengshuang},
  title        = {{Point Transformer} {V3}: Simpler Faster Stronger},
  booktitle    = {Proceedings of the IEEE/CVF Conference on Computer Vision and Pattern Recognition (CVPR)},
  pages        = {4840--4851},
  month        = {June},
  year         = {2024},
}

@inproceedings{graham2018sscn,
  author       = {Graham, Benjamin and Engelcke, Martin and van der Maaten, Laurens},
  title        = {{3D} Semantic Segmentation with Submanifold Sparse Convolutional Networks},
  booktitle    = {Proceedings of the IEEE Conference on Computer Vision and Pattern Recognition (CVPR)},
  pages        = {9224--9232},
  month        = {June},
  year         = {2018},
}

@article{hanocka2019meshcnn,
  author       = {Hanocka, Rana and Hertz, Amir and Fish, Noa and Giryes, Raja and Fleishman, Shachar and Cohen-Or, Daniel},
  title        = {{MeshCNN}: A Network with an Edge},
  journal      = {ACM Transactions on Graphics (SIGGRAPH 2019)},
  volume       = {38},
  number       = {4},
  pages        = {1--12},
  year         = {2019},
}

@article{sharp2022diffusionnet,
  author       = {Sharp, Nicholas and Attaiki, Souhaib and Crane, Keenan and Ovsjanikov, Maks},
  title        = {{DiffusionNet}: Discretization Agnostic Learning on Surfaces},
  journal      = {ACM Transactions on Graphics},
  volume       = {41},
  number       = {3},
  pages        = {1--16},
  year         = {2022},
}

@inproceedings{liang2022meshmae,
  author       = {Liang, Yaqian and Zhao, Shanshan and Yu, Baosheng and Zhang, Jing and He, Fazhi},
  title        = {{MeshMAE}: Masked Autoencoders for {3D} Mesh Data Analysis},
  booktitle    = {Proceedings of the European Conference on Computer Vision (ECCV)},
  volume       = {13663},
  pages        = {37--54},
  year         = {2022},
}

@article{zhou2023met,
  author       = {Zhou, Pengwei and Dong, Xiao and Cao, Juan and Chen, Zhonggui},
  title        = {{MeT}: Mesh Transformer with an Edge},
  journal      = {The Visual Computer},
  volume       = {39},
  number       = {8},
  pages        = {3235--3246},
  year         = {2023},
}

@inproceedings{lambourne2021brepnet,
  author       = {Lambourne, Joseph G. and Willis, Karl D. D. and Jayaraman, Pradeep Kumar and Sanghi, Aditya and Meltzer, Peter and Shayani, Hooman},
  title        = {{BRepNet}: A Topological Message Passing System for Solid Models},
  booktitle    = {Proceedings of the IEEE/CVF Conference on Computer Vision and Pattern Recognition (CVPR)},
  pages        = {12773--12782},
  month        = {June},
  year         = {2021},
}

@inproceedings{jayaraman2021uvnet,
  author       = {Jayaraman, Pradeep Kumar and Sanghi, Aditya and Lambourne, Joseph G. and Willis, Karl D. D. and Davies, Thomas and Shayani, Hooman and Morris, Nigel},
  title        = {{UV-Net}: Learning From Boundary Representations},
  booktitle    = {Proceedings of the IEEE/CVF Conference on Computer Vision and Pattern Recognition (CVPR)},
  pages        = {11703--11712},
  month        = {June},
  year         = {2021},
}

@inproceedings{radford2021clip,
  author       = {Radford, Alec and Kim, Jong Wook and Hallacy, Chris and Ramesh, Aditya and Goh, Gabriel and Agarwal, Sandhini and Sastry, Girish and Askell, Amanda and Mishkin, Pamela and Clark, Jack and Krueger, Gretchen and Sutskever, Ilya},
  title        = {Learning Transferable Visual Models From Natural Language Supervision},
  booktitle    = {Proceedings of the 38th International Conference on Machine Learning (ICML)},
  volume       = {139},
  pages        = {8748--8763},
  year         = {2021},
}

@inproceedings{li2022glip,
  author       = {Li, Liunian Harold and Zhang, Pengchuan and Zhang, Haotian and Yang, Jianwei and Li, Chunyuan and Zhong, Yiwu and Wang, Lijuan and Yuan, Lu and Zhang, Lei and Hwang, Jenq-Neng and Chang, Kai-Wei and Gao, Jianfeng},
  title        = {Grounded Language-Image Pre-training},
  booktitle    = {Proceedings of the IEEE/CVF Conference on Computer Vision and Pattern Recognition (CVPR)},
  pages        = {10965--10975},
  month        = {June},
  year         = {2022},
}

@inproceedings{kirillov2023segmentanything,
  author       = {Kirillov, Alexander and Mintun, Eric and Ravi, Nikhila and Mao, Hanzi and Rolland, Chloe and Gustafson, Laura and Xiao, Tete and Whitehead, Spencer and Berg, Alexander C. and Lo, Wan-Yen and Doll{\'a}r, Piotr and Girshick, Ross},
  title        = {Segment Anything},
  booktitle    = {Proceedings of the IEEE/CVF International Conference on Computer Vision (ICCV)},
  pages        = {4015--4026},
  month        = {October},
  year         = {2023},
}

@inproceedings{ravi2025sam2,
  author       = {Ravi, Nikhila and Gabeur, Valentin and Hu, Yuan-Ting and Hu, Ronghang and Ryali, Chaitanya and Ma, Tengyu and Khedr, Haitham and R{\"a}dle, Roman and Rolland, Chloe and Gustafson, Laura and Mintun, Eric and Pan, Junting and Alwala, Kalyan Vasudev and Carion, Nicolas and Wu, Chao-Yuan and Girshick, Ross and Doll{\'a}r, Piotr and Feichtenhofer, Christoph},
  title        = {{SAM} 2: Segment Anything in Images and Videos},
  booktitle    = {Proceedings of the International Conference on Learning Representations (ICLR)},
  pages        = {28085--28128},
  month        = {May},
  year         = {2025},
}

@inproceedings{carion2026sam3,
  author       = {Carion, Nicolas and Gustafson, Laura and Hu, Yuan-Ting and Debnath, Shoubhik and Hu, Ronghang and Suris Coll-Vinent, Didac and Ryali, Chaitanya and Alwala, Kalyan Vasudev and Khedr, Haitham and Huang, Andrew and Lei, Jie and Ma, Tengyu and Guo, Baishan and Kalla, Arpit and Marks, Markus and Greer, Joseph and Wang, Meng and Sun, Peize and R{\"a}dle, Roman and Afouras, Triantafyllos and Mavroudi, Effrosyni and Xu, Katherine and Wu, Tsung-Han and Zhou, Yu and Momeni, Liliane and Hazra, Rishi and Ding, Shuangrui and Vaze, Sagar and Porcher, Fran{\c{c}}ois and Li, Feng and Li, Siyuan and Kamath, Aishwarya and Cheng, Ho Kei and Doll{\'a}r, Piotr and Ravi, Nikhila and Saenko, Kate and Zhang, Pengchuan and Feichtenhofer, Christoph},
  title        = {{SAM} 3: Segment Anything with Concepts},
  booktitle    = {Proceedings of the International Conference on Learning Representations (ICLR)},
  pages        = {138846--138923},
  month        = {April},
  year         = {2026},
}

@article{oquab2023dinov2,
  author       = {Oquab, Maxime and Darcet, Timoth{\'e}e and Moutakanni, Th{\'e}o and Vo, Huy V. and Szafraniec, Marc and Khalidov, Vasil and Fernandez, Pierre and Haziza, Daniel and Massa, Francisco and El-Nouby, Alaaeldin and Assran, Mahmoud and Ballas, Nicolas and Galuba, Wojciech and Howes, Russell and Huang, Po-Yao and Li, Shang-Wen and Misra, Ishan and Rabbat, Michael and Sharma, Vasu and Synnaeve, Gabriel and Xu, Hu and J{\'e}gou, Herv{\'e} and Mairal, Julien and Labatut, Patrick and Joulin, Armand and Bojanowski, Piotr},
  title        = {{DINO}v2: Learning Robust Visual Features without Supervision},
  journal      = {Transactions on Machine Learning Research},
  year         = {2024},
}

@inproceedings{liu2024groundingdino,
  author       = {Liu, Shilong and Zeng, Zhaoyang and Ren, Tianhe and Li, Feng and Zhang, Hao and Yang, Jie and Jiang, Qing and Li, Chunyuan and Yang, Jianwei and Su, Hang and Zhu, Jun and Zhang, Lei},
  title        = {{Grounding DINO}: Marrying {DINO} with Grounded Pre-Training for Open-Set Object Detection},
  booktitle    = {Proceedings of the European Conference on Computer Vision (ECCV)},
  pages        = {38--55},
  year         = {2024},
}

@article{team2025gemini,
  author       = {{Gemini Team}},
  title        = {Gemini: A Family of Highly Capable Multimodal Models},
  journal      = {arXiv preprint arXiv:2312.11805v5},
  year         = {2025},
  note         = {Version 5, May 9, 2025; first released in 2023},
}

@inproceedings{yang2023sam3d,
  author       = {Yang, Yunhan and Wu, Xiaoyang and He, Tong and Zhao, Hengshuang and Liu, Xihui},
  title        = {{SAM3D}: Segment Anything in {3D} Scenes},
  booktitle    = {ICCV Workshop on Open-Vocabulary 3D Scene Understanding (OpenSUN3D)},
  month        = {October},
  year         = {2023},
}

@inproceedings{xu2023sampro3d,
  author       = {Xu, Mutian and Yin, Xingyilang and Qiu, Lingteng and Liu, Yang and Tong, Xin and Han, Xiaoguang},
  title        = {{SAMPro3D}: Locating {SAM} Prompts in {3D} for Zero-Shot Instance Segmentation},
  booktitle    = {Proceedings of the International Conference on 3D Vision (3DV)},
  pages        = {1222--1232},
  year         = {2025},
}

@article{yang2024sampart3d,
  author       = {Yang, Yunhan and Huang, Yukun and Guo, Yuan-Chen and Lu, Liangjun and Wu, Xiaoyang and Lam, Edmund Y. and Cao, Yan-Pei and Liu, Xihui},
  title        = {{SAMPart3D}: Segment Any Part in {3D} Objects},
  journal      = {arXiv preprint arXiv:2411.07184},
  year         = {2024},
}

@inproceedings{liu2023partslip,
  author       = {Liu, Minghua and Zhu, Yinhao and Cai, Hong and Han, Shizhong and Ling, Zhan and Porikli, Fatih and Su, Hao},
  title        = {{PartSLIP}: Low-shot Part Segmentation for {3D} Point Clouds via Pretrained Image-Language Models},
  booktitle    = {Proceedings of the IEEE/CVF Conference on Computer Vision and Pattern Recognition (CVPR)},
  pages        = {21736--21746},
  month        = {June},
  year         = {2023},
}

@inproceedings{abdelreheem2023satr,
  author       = {Abdelreheem, Ahmed and Skorokhodov, Ivan and Ovsjanikov, Maks and Wonka, Peter},
  title        = {{SATR}: Zero-shot Semantic Segmentation of {3D} Shapes},
  booktitle    = {Proceedings of the IEEE/CVF International Conference on Computer Vision (ICCV)},
  pages        = {15166--15179},
  month        = {October},
  year         = {2023},
}

@inproceedings{zhou2023partslippp,
  author       = {Zhou, Yuchen and Gu, Jiayuan and Li, Xuanlin and Liu, Minghua and Su, Hao},
  title        = {{PartSLIP++}: Enhancing Low-Shot {3D} Part Segmentation via Multi-View Instance Segmentation and Maximum Likelihood Estimation},
  booktitle    = {ICCV Workshop on Wild 3D: 3D Modeling, Reconstruction, and Generation in the Wild (Wild3D)},
  month        = {October},
  year         = {2025},
}

@inproceedings{xue2023zerops,
  author       = {Xue, Yuheng and Chen, Nenglun and Liu, Jun and Sun, Wenyun},
  title        = {{ZeroPS}: High-Quality Cross-Modal Knowledge Transfer for Zero-Shot {3D} Part Segmentation},
  booktitle    = {Proceedings of the International Conference on 3D Vision (3DV)},
  pages        = {1328--1339},
  year         = {2025},
}

@inproceedings{zhong2024meshsegmenter,
  author       = {Zhong, Ziming and Xu, Yanyu and Li, Jing and Xu, Jiale and Li, Zhengxin and Yu, Chaohui and Gao, Shenghua},
  title        = {{MeshSegmenter}: Zero-shot Mesh Semantic Segmentation via Texture Synthesis},
  booktitle    = {Proceedings of the European Conference on Computer Vision (ECCV)},
  pages        = {182--199},
  year         = {2024},
}

@inproceedings{umam2024partdistill,
  author       = {Umam, Ardian and Yang, Cheng-Kun and Chen, Min-Hung and Chuang, Jen-Hui and Lin, Yen-Yu},
  title        = {{PartDistill}: {3D} Shape Part Segmentation by Vision-Language Model Distillation},
  booktitle    = {Proceedings of the IEEE/CVF Conference on Computer Vision and Pattern Recognition (CVPR)},
  pages        = {3470--3479},
  month        = {June},
  year         = {2024},
}

@inproceedings{ma2025find3d,
  author       = {Ma, Ziqi and Yue, Yisong and Gkioxari, Georgia},
  title        = {Find Any Part in {3D}},
  booktitle    = {Proceedings of the IEEE/CVF International Conference on Computer Vision (ICCV)},
  pages        = {7818--7827},
  month        = {October},
  year         = {2025},
}

@inproceedings{zhou2025pointsam,
  author       = {Zhou, Yuchen and Gu, Jiayuan and Chiang, Tung Yen and Xiang, Fanbo and Su, Hao},
  title        = {{Point-SAM}: Promptable {3D} Segmentation Model for Point Clouds},
  booktitle    = {Proceedings of the International Conference on Learning Representations (ICLR)},
  pages        = {56850--56869},
  month        = {May},
  year         = {2025},
}

@inproceedings{zhu2026partsam,
  author       = {Zhu, Zhe and Wan, Le and Xu, Rui and Zhang, Yiheng and Chen, Honghua and Dou, Zhiyang and Lin, Cheng and Liu, Yuan and Wei, Mingqiang},
  title        = {{PartSAM}: A Scalable Promptable Part Segmentation Model Trained on Native {3D} Data},
  booktitle    = {Proceedings of the International Conference on Learning Representations (ICLR)},
  pages        = {132469--132493},
  month        = {April},
  year         = {2026},
}

@inproceedings{Hadgi_2026_CVPR,
  author       = {Hadgi, Souhail and Gong, Bingchen and Sundararaman, Ramana and Pierson, Emery and Li, Lei and Wonka, Peter and Ovsjanikov, Maks},
  title        = {{PatchAlign3D}: Local Feature Alignment for Dense {3D} Shape Understanding},
  booktitle    = {Proceedings of the IEEE/CVF Conference on Computer Vision and Pattern Recognition (CVPR)},
  pages        = {3014--3023},
  month        = {June},
  year         = {2026},
}

@inproceedings{Su_2026_CVPR,
  author       = {Su, Han and Huang, Tianyu and Wan, Zichen and Wu, Xiaohe and Zuo, Wangmeng},
  title        = {{S$^2$AM3D}: Scale-controllable Part Segmentation of {3D} Point Clouds},
  booktitle    = {Proceedings of the IEEE/CVF Conference on Computer Vision and Pattern Recognition (CVPR)},
  pages        = {14357--14366},
  month        = {June},
  year         = {2026},
}

@inproceedings{Jin_2026_CVPR,
  author       = {Jin, Li and Chen, Weikai and Wang, Yujie and Yin, Yingda and Hu, Zeyu and Zhang, Runze and Luo, Keyang and Qian, Shengju and Wang, Xin and Qin, Xueying},
  title        = {{CoSMo3D}: Open-World Promptable {3D} Semantic Segmentation through {LLM}-Guided Canonical Spatial Modeling},
  booktitle    = {Proceedings of the IEEE/CVF Conference on Computer Vision and Pattern Recognition (CVPR)},
  pages        = {14325--14334},
  month        = {June},
  year         = {2026},
}

@inproceedings{zhou2026meshfm,
  author       = {Zhou, Jinfan and Liu, Richard and Lang, Itai and Hanocka, Rana},
  title        = {{MeshFM}: {2D} Features Are All You Need for {3D} Shape Understanding},
  booktitle    = {Proceedings of the European Conference on Computer Vision (ECCV)},
  month        = {September},
  year         = {2026},
}

@inproceedings{petrovic-2001-solving,
  author       = {Petrovi\v{c}, Pavel},
  title        = {Solving {LEGO} Brick Layout Problem using Evolutionary Algorithms},
  booktitle    = {Proceedings of the Norsk Informatikkonferanse (NIK)},
  pages        = {87--97},
  year         = {2001},
}

@inproceedings{peysakhovRepresentationEvolutionLegobased,
  author       = {Peysakhov, Maxim and Galinskaya, Vlada and Regli, William C.},
  title        = {Representation and Evolution of {LEGO}-Based Assemblies},
  booktitle    = {Proceedings of the Seventeenth National Conference on Artificial Intelligence (AAAI)},
  pages        = {1089},
  year         = {2000},
}

@inproceedings{leeFindingOptimalLEGO2015,
  author       = {Lee, Sangyeop and Kim, Jinhyun and Kim, Jae Woo and Moon, Byung-Ro},
  title        = {Finding an Optimal {LEGO}\textsuperscript{\textregistered} Brick Layout of Voxelized {3D} Object Using a Genetic Algorithm},
  booktitle    = {Proceedings of the Annual Conference on Genetic and Evolutionary Computation (GECCO)},
  pages        = {1215--1222},
  month        = {July},
  year         = {2015},
}

@article{zhou-2019-architectural-lego,
  author       = {Zhou, Jie and Chen, Xuejin and Xu, Ying-Qing},
  title        = {Automatic Generation of Vivid {LEGO} Architectural Sculptures},
  journal      = {Computer Graphics Forum},
  volume       = {38},
  number       = {6},
  pages        = {31--42},
  year         = {2019},
}

@article{xu-2019-computational-technic,
  author       = {Xu, Hao and Hui, Ka-Hei and Fu, Chi-Wing and Zhang, Hao},
  title        = {Computational \lego Technic Design},
  journal      = {ACM Transactions on Graphics (SIGGRAPH Asia 2019)},
  volume       = {38},
  number       = {6},
  pages        = {1--15},
  year         = {2019},
}

@article{zhou-2023-lego-sketch-art,
  author       = {Zhou, Mingjun and Ge, Jiahao and Xu, Hao and Fu, Chi-Wing},
  title        = {Computational Design of \lego Sketch Art},
  journal      = {ACM Transactions on Graphics (SIGGRAPH Asia 2023)},
  volume       = {42},
  number       = {6},
  pages        = {1--15},
  year         = {2023},
}

@article{ge-2024-lego-figurines,
  author       = {Ge, Jiahao and Zhou, Mingjun and Bao, Wenrui and Xu, Hao and Fu, Chi-Wing},
  title        = {Creating {LEGO} Figurines from Single Images},
  journal      = {ACM Transactions on Graphics (SIGGRAPH 2024)},
  volume       = {43},
  number       = {4},
  pages        = {1--16},
  year         = {2024},
}

@inproceedings{boinski2022howtosortthem,
  author       = {Boi{\'n}ski, Tomasz and Zawora, Konrad and Szyma{\'n}ski, Julian},
  title        = {How to Sort Them? A Network for {LEGO} Bricks Classification},
  booktitle    = {Proceedings of the International Conference on Computational Science (ICCS)},
  pages        = {627--640},
  year         = {2022},
}

@inproceedings{guo2024treesba,
  author       = {Guo, Mengqi and Li, Chen and Zhao, Yuyang and Lee, Gim Hee},
  title        = {{TreeSBA}: Tree-Transformer for Self-Supervised Sequential Brick Assembly},
  booktitle    = {Proceedings of the European Conference on Computer Vision (ECCV)},
  pages        = {35--51},
  year         = {2024},
}

@inproceedings{chung2021brickbybrick,
  author       = {Chung, Hyunsoo and Kim, Jungtaek and Knyazev, Boris and Lee, Jinhwi and Taylor, Graham W. and Park, Jaesik and Cho, Minsu},
  title        = {Brick-by-Brick: Combinatorial Construction with Deep Reinforcement Learning},
  booktitle    = {Advances in Neural Information Processing Systems (NeurIPS)},
  volume       = {34},
  pages        = {5745--5757},
  year         = {2021},
}

@inproceedings{walsman2022breakandmake,
  author       = {Walsman, Aaron and Zhang, Muru and Kotar, Klemen and Desingh, Karthik and Farhadi, Ali and Fox, Dieter},
  title        = {Break and Make: Interactive Structural Understanding Using {LEGO} Bricks},
  booktitle    = {Proceedings of the European Conference on Computer Vision (ECCV)},
  pages        = {90--107},
  year         = {2022},
}

@inproceedings{walsman2024learningbuild,
  author       = {Walsman, Aaron and Zhang, Muru and Fishman, Adam and Farhadi, Ali and Fox, Dieter},
  title        = {Learning to Build by Building Your Own Instructions},
  booktitle    = {Proceedings of the European Conference on Computer Vision (ECCV)},
  pages        = {261--278},
  year         = {2024},
}

@article{ge-2025-lego-maker,
  author       = {Ge, Jiahao and Zhou, Mingjun and Zheng, Hanyou and Xu, Hao and Fu, Chi-Wing},
  title        = {{LEGO}-Maker: Autoregressive Image-Conditioned {LEGO} Model Creation},
  journal      = {ACM Transactions on Graphics (SIGGRAPH Asia 2025)},
  volume       = {44},
  number       = {6},
  pages        = {1--15},
  year         = {2025},
}

@misc{christiansen1961toy,
  author       = {Christiansen, Godtfred Kirk},
  title        = {Toy Building Brick},
  howpublished = {{U.S. Patent 3,005,282}},
  month        = {October},
  year         = {1961}
}

@misc{ldraw_omr,
  author       = {{LDraw.org}},
  title        = {Official Model Repository ({OMR})},
  year         = {n.d.},
  howpublished = {\url{https://library.ldraw.org/omr}},
  note         = {Accessed September 3, 2026},
}

@inproceedings{wu2025sonata,
  author       = {Wu, Xiaoyang and DeTone, Daniel and Frost, Duncan and Shen, Tianwei and Xie, Chris and Yang, Nan and Engel, Jakob and Newcombe, Richard and Zhao, Hengshuang and Straub, Julian},
  title        = {Sonata: Self-Supervised Learning of Reliable Point Representations},
  booktitle    = {Proceedings of the IEEE/CVF Conference on Computer Vision and Pattern Recognition (CVPR)},
  pages        = {22193--22204},
  month        = {June},
  year         = {2025},
}

@article{huangfu2018highs,
  author       = {Huangfu, Qi and Hall, J. A. J.},
  title        = {Parallelizing the Dual Revised Simplex Method},
  journal      = {Mathematical Programming Computation},
  volume       = {10},
  number       = {1},
  pages        = {119--142},
  year         = {2018},
}

@article{cao2025hunyuanimage,
  author       = {{Tencent Hunyuan Foundation Model Team}},
  title        = {{HunyuanImage} 3.0 Technical Report},
  journal      = {arXiv preprint arXiv:2509.23951v3},
  year         = {2026},
  note         = {Version 3, June 26, 2026; first released in 2025},
}

@inproceedings{zhu2025rethinking,
  author       = {Zhu, Runsong and Qiu, Shi and Liu, Zhengzhe and Hui, Ka-Hei and Wu, Qianyi and Heng, Pheng-Ann and Fu, Chi-Wing},
  title        = {Rethinking End-to-End {2D} to {3D} Scene Segmentation in Gaussian Splatting},
  booktitle    = {Proceedings of the IEEE/CVF Conference on Computer Vision and Pattern Recognition (CVPR)},
  pages        = {3656--3665},
  month        = {June},
  year         = {2025},
}

@inproceedings{zhu2024pcf,
  title={Pcf-lift: Panoptic lifting by probabilistic contrastive fusion},
  author={Zhu, Runsong and Qiu, Shi and Wu, Qianyi and Hui, Ka-Hei and Heng, Pheng-Ann and Fu, Chi-Wing},
  booktitle={European Conference on Computer Vision},
  pages={92--108},
  year={2024},
  organization={Springer}
}

@article{zhu2026cos3d,
  title={Cos3d: Collaborative open-vocabulary 3d segmentation},
  author={Zhu, Runsong and Hui, Ka-Hei and Liu, Zhengzhe and Wu, Qianyi and Tang, Weiliang and Qiu, Shi and Heng, Pheng-Ann and Fu, Chi-Wing},
  journal={Advances in Neural Information Processing Systems},
  volume={38},
  pages={11351--11371},
  year={2026}
}

@article{zhu2026eps3d,
  title={EPS3D: End-to-End Feed-Forward 3D Panoptic Segmentation},
  author={Zhu, Runsong and Guo, Jiaxin and Guo, Xiaoyang and Liu, Zhengzhe and Hui, Ka-Hei and Yin, Wei and Chen, Kai and Chen, Wei and Ren, Weiqiang and Liu, Yunhui and others},
  journal={arXiv preprint arXiv:2606.08980},
  year={2026}
}

@inproceedings{ling2026feature,
  title={Feature-Mesh: Semantic Mesh Reconstruction for Open-Vocabulary 3D Segmentation within One Minute},
  author={Ling, Zhen and Zhu, Runsong and Duan, Zhixin and Mao, Qingzhou},
  booktitle={Proceedings of the Asian Conference on Computer Vision},
  pages={695--712},
  year={2026}
}

@article{liu2026entity3r,
  title={Entity3R: An End-to-End Entity-Aware Geometric Foundation Model},
  author={Liu, Jinfeng and Zhu, Runsong and Yin, Wei and Guo, Xiaoyang and Bao, Yanqi and Ren, Weiqiang and Zhang, Qian and Chen, Zhengqing and Xu, Dan},
  journal={arXiv preprint arXiv:2611.35909},
  year={2026}
}
